\documentclass[lettersize,journal]{IEEEtran}
\usepackage{amsmath,amsfonts}
\usepackage{algorithmic}
\usepackage{tabularx}
\usepackage{array}
\usepackage[caption=false,font=normalsize,labelfont=sf,textfont=sf]{subfig}
\usepackage{textcomp}
\usepackage{stfloats}
\usepackage{url}
\usepackage{verbatim}
\usepackage{graphicx}
\usepackage{multirow}
\usepackage{booktabs}
\usepackage{makecell}

\usepackage{cite}
\usepackage[table]{xcolor}
\usepackage{xcolor}
\usepackage{cuted}
\usepackage{capt-of}
\usepackage{pifont}

\newcommand{\xmark}{\ensuremath{\times}}

\definecolor{citeblue}{RGB}{0,102,204}
\definecolor{brightred}{RGB}{220,0,0}
\definecolor{grayblue}{RGB}{225,238,248}

\newcolumntype{Y}{>{\centering\arraybackslash}X}

\usepackage[
    colorlinks=true,
    linkcolor=brightred,
    citecolor=citeblue,
    urlcolor=citeblue
]{hyperref}

\def\BibTeX{{\rm B\kern-.05em{\sc i\kern-.025em b}\kern-.08em
    T\kern-.1667em\lower.7ex\hbox{E}\kern-.125emX}}
\usepackage{balance}
\begin{document}
\title{\raisebox{-0.20\height}{
    \includegraphics[height=1cm]{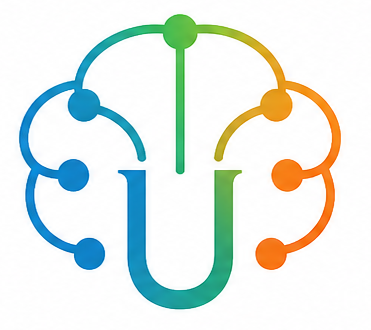}
}
\hspace{-1em}
UniBraD: A Unified Multimodal Multitask Framework for Non-invasive Brain Decoding
}
\author{{%
Yulin~Zhou\textsuperscript{\dag},
Jintao~Guo\textsuperscript{\dag},
Shumeng~Li, Luyang~Cao, Jian~Zhang,\\[2pt]

Jingyu~Zhou, Liwen~Wan,
Hairong~Zheng\textsuperscript{*}, and
Yinghuan~Shi\textsuperscript{*}
}
\vspace{1mm}
\IEEEcompsocitemizethanks{%
\IEEEcompsocthanksitem \textsuperscript{\dag}Yulin~Zhou and Jintao~Guo contributed equally to this work.
\IEEEcompsocthanksitem \textsuperscript{*}Corresponding authors: Hairong Zheng and Yinghuan Shi.
\IEEEcompsocthanksitem Yulin~Zhou, Jintao~Guo, Shumeng~Li, Luyang~Cao,
Jian~Zhang, Jingyu~Zhou, and Yinghuan~Shi are with
the State Key Laboratory for Novel Software Technology
and the Institute of Brain-Machine Interface,
Nanjing University, Nanjing 210023, China.
They are also with the Jiangsu Key Laboratory of
Brain-Machine Intelligence Technology and Systems,
Nanjing, China. E-mail: zhouyulin@smail.nju.edu.cn;guojintao@smail.nju.edu.cn; lism@smail.nju.edu.cn; caoluyang@smail.nju.edu.cn;zhang.jian@nju.edu.cn; 
zhoujingyu@smail.nju.edu.cn; 
syh@nju.edu.cn.
\IEEEcompsocthanksitem Liwen~Wan is with the Shenzhen Institute of Advanced Technology, Chinese Academy of Sciences, Shenzhen 518055, China. E-mail: lw.wan@siat.ac.cn.
\IEEEcompsocthanksitem Hairong~Zheng is with the Institute of Brain-Machine Interface, Nanjing University, Nanjing 210023, China, and also with the Shenzhen Institute of Advanced Technology, Chinese Academy of Sciences, Shenzhen 518055, China. E-mail: hr.zheng@nju.edu.cn.}}

\IEEEaftertitletext{%
\vspace{-2.5\baselineskip}
\noindent
\begin{minipage}{\textwidth}
    \centering

    \includegraphics[
        width=\textwidth,
        trim={0 0 0 0},
        clip
    ]{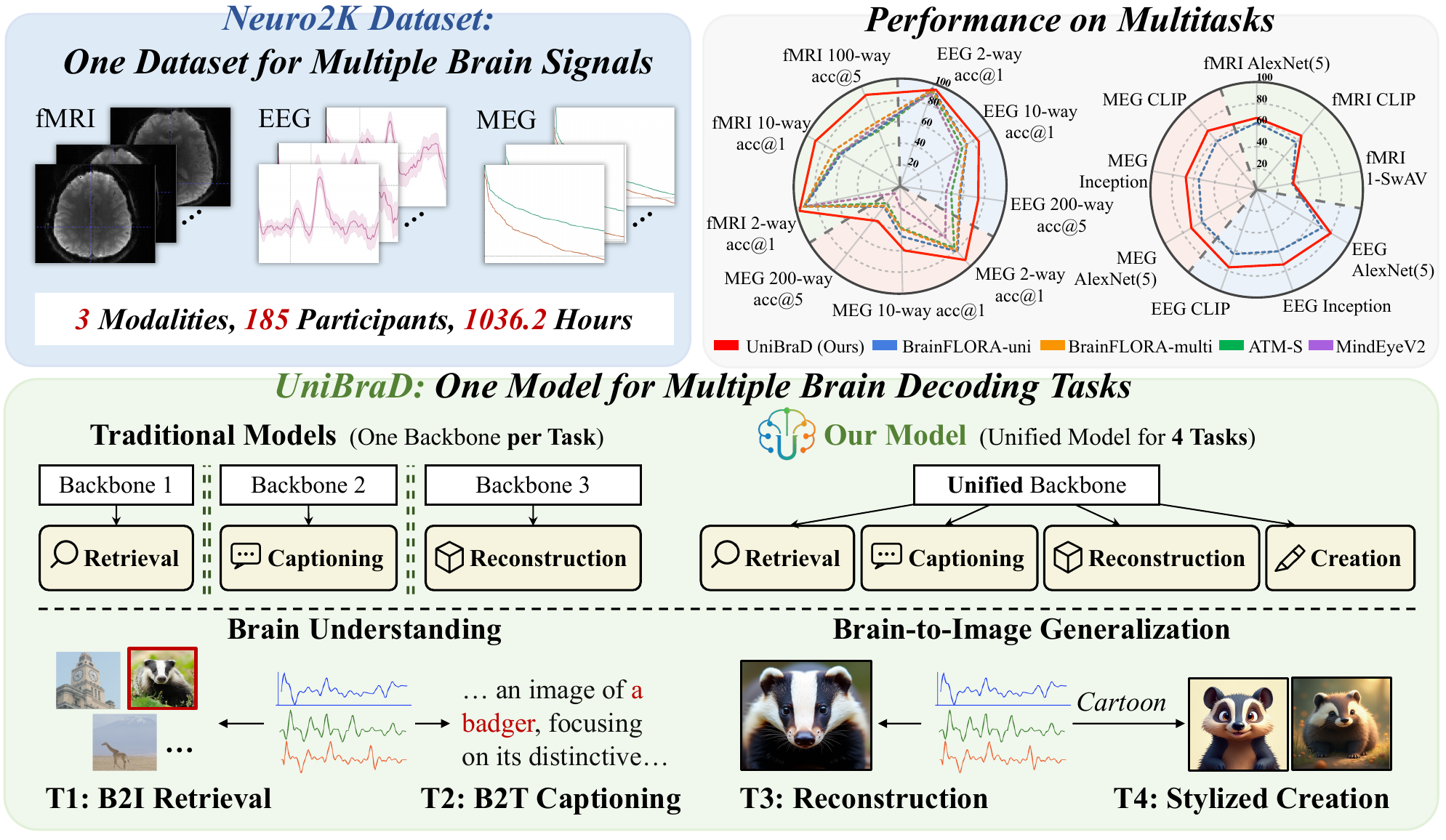}

    \vspace{-2mm}

    \captionof{figure}{\textbf{Overview of UniBraD.}
    UniBraD provides a unified framework for decoding non-invasive neural
    signals across EEG, MEG, and fMRI. Neural responses elicited by visual
    stimuli are mapped into a shared representation, enabling multiple
    downstream tasks within a single model, including image retrieval,
    semantic captioning, visual reconstruction, and brain-guided image
    editing. The radar plots summarize performance on multimodal retrieval
    and reconstruction benchmarks, respectively, comparing UniBraD with
    BrainFLORA-uni, BrainFLORA-multi~\cite{li2025brainflora},
    MindEye2~\cite{scotti2024mindeye2}, and
    ATM-S~\cite{li2024eegvisual}.}
    \label{fig:framework}

\end{minipage}
\vspace{2mm}
}
\maketitle

\begin{abstract}
Recent progress in vision--language and generative models has substantially accelerated the development of non-invasive brain decoding. However, existing studies typically investigate hemodynamic signals measured by fMRI and electrophysiological signals measured by EEG or MEG in isolation, leaving unified decoding across these fundamentally different neural modalities largely underexplored. Meanwhile, most multimodal approaches remain task-specific, relying on separate architectures, output heads, and optimization objectives for individual decoding tasks. Extending such systems to new output formats consequently requires substantial model redesign and retraining, limiting their scalability beyond a predefined set of tasks. General-purpose models for natural-image understanding and generation offer a promising solution by formulating heterogeneous decoding objectives within a unified framework, thereby supporting emerging applications, such as brain-guided image editing and stylized generation, without requiring a separate decoder for each task. To this end, we introduce \textbf{UniBraD}, a unified multimodal multitask framework for decoding fMRI, EEG, and MEG signals. To support unified training and evaluation, we further construct \textbf{Neuro2K}, which harmonizes public fMRI, EEG, and MEG recordings at the visual-concept level, covering 2,341 unique concepts from 185 participants and approximately 1,036.2 recording hours. UniBraD maps heterogeneous neural observations into shared brain tokens and decodes them with a general-purpose vision--language generative backbone. Conditioned on task instructions, the unified model supports brain-to-image retrieval, brain-to-text caption generation, brain-to-image reconstruction, and brain-guided image editing. A lightweight modality-aware adaptation mechanism further captures modality-specific signal characteristics without requiring separately designed decoding backbones. Experiments on three public datasets, THINGS-fMRI, THINGS-EEG2, and THINGS-MEG, demonstrate that UniBraD consistently outperforms both modality-specific and unified baselines across neural modalities and decoding tasks. In semantic retrieval, UniBraD improves accuracy over the strongest competing method by 14.25 \%, with consistent gains across fMRI, EEG, and MEG. Compared with state-of-the-art task-specific multimodal brain-decoding models, UniBraD improves CLIP-based image reconstruction similarity by an average of 18.8\% across fMRI, EEG, and MEG. The code is available at \url{https://github.com/Yulia-lin/UniBraD}.
\end{abstract}


\section{Introduction}

Non-invasive brain decoding aims to infer perceptual, semantic, or linguistic information from human brain activity. 
Recent advances in deep learning have substantially improved this field by enabling mappings from neural recordings to high-level visual and semantic representations. 
Early encoding and decoding studies showed that functional brain responses contain rich information about visual features, object categories and latent perceptual variables \cite{naselaris2011encoding}. 
More recently, vision-language models and generative models have enabled increasingly accurate stimulus retrieval and image reconstruction from non-invasive neural recordings\cite{takagi2023high}\cite{chen2023seeing}. 
These developments suggest that brain decoding is moving beyond simple category prediction toward more general interfaces that can reconstruct, retrieve, and describe perceived content.

The rapid maturation of vision--language generative models has substantially expanded the scope of non-invasive brain decoding \cite{radford2021learning}\cite{lipman2022flow}\cite{bagel}. Recent studies have extended neural decoding from a single task (\textit{e.g.}, category prediction \cite{kay2008identifying}\cite{horikawa2017generic} or visual-stimulus retrieval \cite{ma2025brainclip}) to more difficult tasks (\textit{e.g.}, visual stimulus reconstruction \cite{takagi2023high}\cite{scotti2023reconstructing}\cite{wang2024mindbridge}, image captioning from brain activity \cite{tang2023semantic}\cite{duan2023dewave}, and brain-guided image editing \cite{zhou2026neural}\cite{li2026mindau}). In parallel, fMRI, EEG, and MEG provide complementary views of neural processing rather than interchangeable measurements. fMRI captures spatially distributed hemodynamic responses with relatively high spatial specificity, whereas EEG and MEG record rapidly evolving electrophysiological activity with millisecond-level temporal resolution \cite{logothetis2008what}\cite{baillet2001electromagnetic}. Jointly modeling these modalities therefore offers the potential to characterize not only \emph{where} visual information is represented in the brain, but also \emph{when} the corresponding representations emerge \cite{cichy2014resolving}\cite{huster2012methods}. Nevertheless, existing studies typically decode fMRI, EEG, and MEG signals in isolation, leaving the potentially complementary neural information across hemodynamic and electrophysiological modalities largely underexploited.

Moreover, despite the increasing diversity of decoding outputs, existing methods \cite{li2025brainflora}\cite{scotti2024mindeye2}\cite{li2024eegvisual} generally remain task-specific, assigning separate backbones, output heads, or optimization objectives to individual tasks. Extending such systems to a new output format consequently requires substantial architectural redesign and retraining. These limitations motivate a unified framework that can exploit complementary neural measurements while supporting diverse understanding and generation tasks through a shared model.
This naturally raises a fundamental question: \textbf{Can we construct a unified brain-decoding model that jointly supports heterogeneous neural modalities and diverse decoding tasks without modality- or task-specific architectural redesign?}

\begin{figure}
    \centering
    \includegraphics[width=\linewidth]{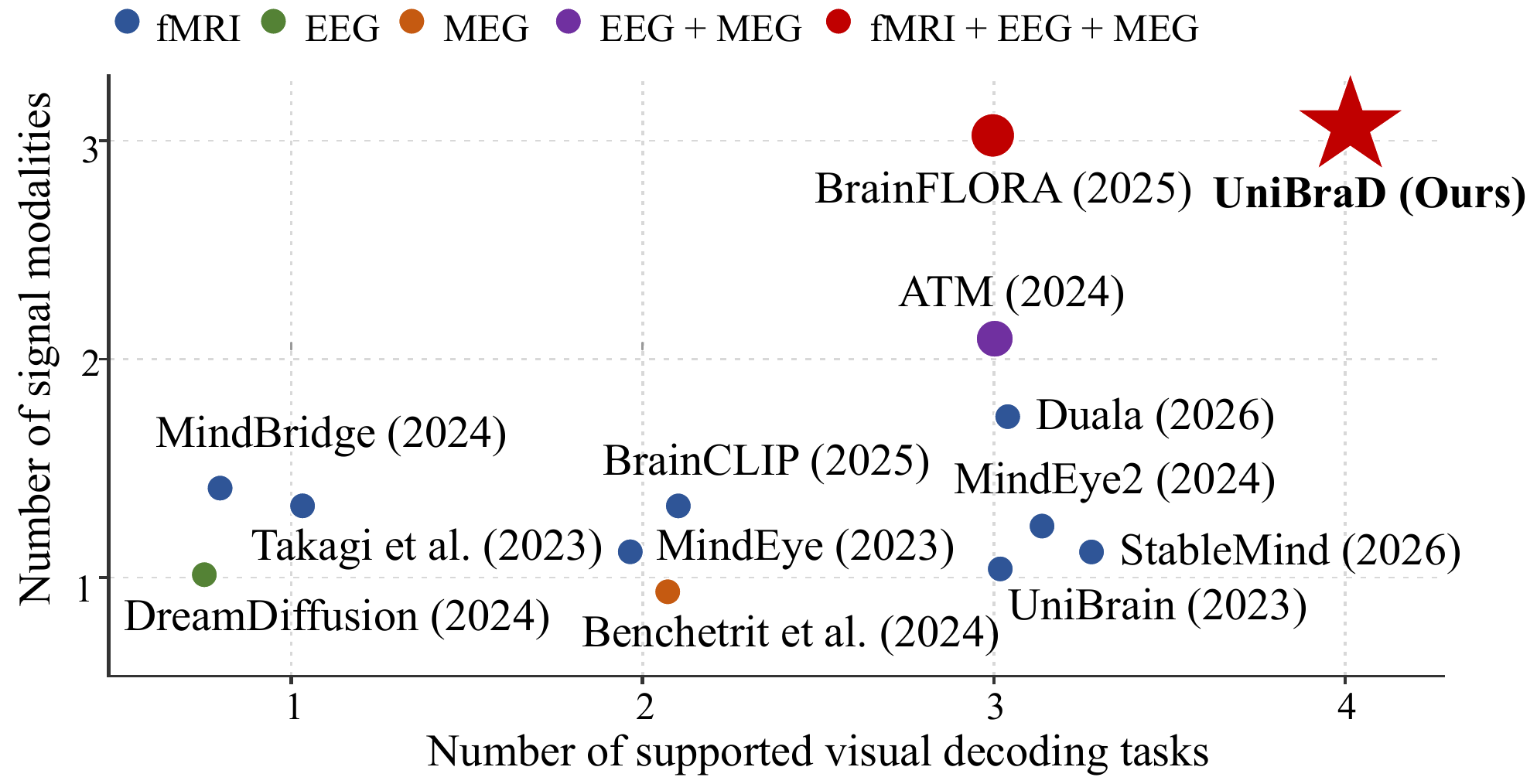}
    \caption{\textbf{Modality and task coverage of representative non-invasive brain decoding models.}
We compare Takagi et al.~\cite{takagi2023high},
MindEye~\cite{scotti2023reconstructing},
MindEye2~\cite{scotti2024mindeye2},
MindBridge~\cite{wang2024mindbridge},
UniBrain~\cite{mai2023unibrain},
BrainCLIP~\cite{ma2025brainclip},
DreamDiffusion~\cite{bai2024dreamdiffusion},
Benchetrit et al.~\cite{benchetrit2024brain}, Duala~\cite{li2026duala}, StableMind~\cite{guo2026stablemind}, 
ATM~\cite{li2024eegvisual}, and
BrainFLORA~\cite{li2025brainflora}
in terms of the number of supported neural signal modalities and brain decoding tasks.
\textbf{UniBraD (Ours)} provides the broadest coverage, supporting three modalities and four tasks within a unified framework.
}
    \label{fig:intro2}
\vspace{-3mm}
\end{figure}

Despite this potential, unified multimodal and multitask brain decoding involves two coupled challenges: \textit{cross-modal representation alignment} and \textit{cross-task objective coordination}. First, \textit{cross-modal representation alignment} is difficult because fMRI, EEG, and MEG differ fundamentally in their sensing mechanisms, signal dimensionality, spatial organization, temporal resolution, and noise characteristics. Cross-modal alignment is further complicated by the fact that multimodal neural datasets are typically collected independently with no sample-level correspondence, while the limited scale of available neural recordings provides insufficient paired supervision for directly learning modality alignment. The difficulty is further compounded by the fact that existing datasets are typically collected independently using different participants, experimental designs, and preprocessing protocols \cite{takagi2023high}\cite{bai2024dreamdiffusion}\cite{xiao2025brainomni}. Consequently, direct sample-level correspondence across modalities is rarely available. A unified representation must therefore align their shared semantic information without discarding the modality-specific spatial and temporal structures that make these signals complementary.

Second, common decoding tasks, such as visual retrieval, image reconstruction, caption generation, and image editing, impose substantially different requirements on multimodal representations and output spaces. \textit{Cross-task objective coordination} is therefore challenging because different decoding tasks require neural representations at distinct levels of abstraction and are optimized in heterogeneous target spaces. Specifically, retrieval requires discriminative features that preserve semantic distinctions among candidate stimuli \cite{ma2025brainclip}, whereas reconstruction depends on sufficiently detailed visual information to condition generative synthesis \cite{takagi2023high}\cite{scotti2023reconstructing}. Caption generation further requires perceptual evidence to be abstracted into linguistic concepts and coherent token sequences \cite{tang2023semantic}\cite{duan2023dewave}. Image editing introduces an additional requirement for instruction-conditioned transformations that modify task-relevant content while preserving unrelated visual information \cite{brooks2023instructpix2pix}. Jointly optimizing these objectives may introduce imbalanced loss scales, conflicting gradients, and negative transfer across tasks \cite{kendall2018multi}\cite{yu2020gradient}. The central challenge is therefore to construct shared yet modality-sensitive brain tokens that preserve both fine-grained visual information and high-level semantics, together with an instruction-conditioned backbone that can selectively activate task-relevant capabilities across independently collected fMRI, EEG, and MEG datasets.

To address the coupled challenges of \textit{cross-modal representation alignment} and \textit{cross-task objective coordination}, we further propose a \underline{Uni}fied Multimodal Multitask \underline{Bra}in \underline{D}ecoding model, termed \textbf{UniBraD}. To facilitate unified learning across heterogeneous neural modalities, we first construct \textbf{Neuro2K}, a multimodal brain-decoding benchmark by harmonizing public fMRI, EEG, and MEG datasets at the visual-concept level. Neuro2K contains 2,341 visual concepts from 185 participants and approximately 1,036.2 recording hours, providing shared visual--semantic supervision for independently collected neural recordings without requiring sample-level correspondence across modalities. As illustrated in Fig.~\ref{fig:framework}, UniBraD replaces modality- and task-specific decoding pipelines with a shared brain-token interface and an instruction-conditioned decoding backbone. Modality-specific neural stems preserve the native spatial or temporal structures of fMRI, EEG, and MEG, while a shared cross-attention tokenizer converts heterogeneous neural representations into fixed-length brain tokens. On top of this common interface, task instructions condition the same backbone to perform semantic retrieval, image reconstruction, caption generation, and image editing. To retain modality-dependent characteristics without duplicating the backbone, we further introduce parameter-efficient MoE--LoRA adaptation~\cite{hu2021lora}\cite{jiang2024mixtral}, which provides lightweight specialization for heterogeneous neural signals. Our contributions are summarized as follows:
\begin{itemize}
\item We construct \textbf{Neuro2K}, a unified multimodal brain-decoding benchmark by harmonizing public fMRI, EEG, and MEG datasets through 2,341 visual concepts. Neuro2K covers 185 participants and approximately 1,036.2 recording hours, providing a common basis for training and evaluating retrieval, image reconstruction, and caption generation across heterogeneous neural modalities.
\item We propose \textbf{UniBraD}, a unified multimodal and multitask model for non-invasive brain decoding, enabling heterogeneous fMRI, EEG, and MEG signals to support multiple decoding tasks within a shared backbone.
\item We develop an \textbf{instruction-conditioned multitask decoding paradigm with parameter-efficient MoE--LoRA adaptation}, combining retrieval, reconstruction, caption generation, and image editing without introducing separate task-specific architectures.
\end{itemize}

Extensive experiments across fMRI, EEG, and MEG demonstrate the effectiveness of the proposed framework. UniBraD improves brain-to-image retrieval by 14.25 \% (74.51\% vs.~60.26\%) over the strongest competing result and improves average CLIP-based image reconstruction similarity by 18.8\% (71.20\% vs. 59.90\%) compared with the latest competitor~\cite{li2025brainflora}.

\begin{figure*}
    \centering
    \includegraphics[width=0.95\linewidth]{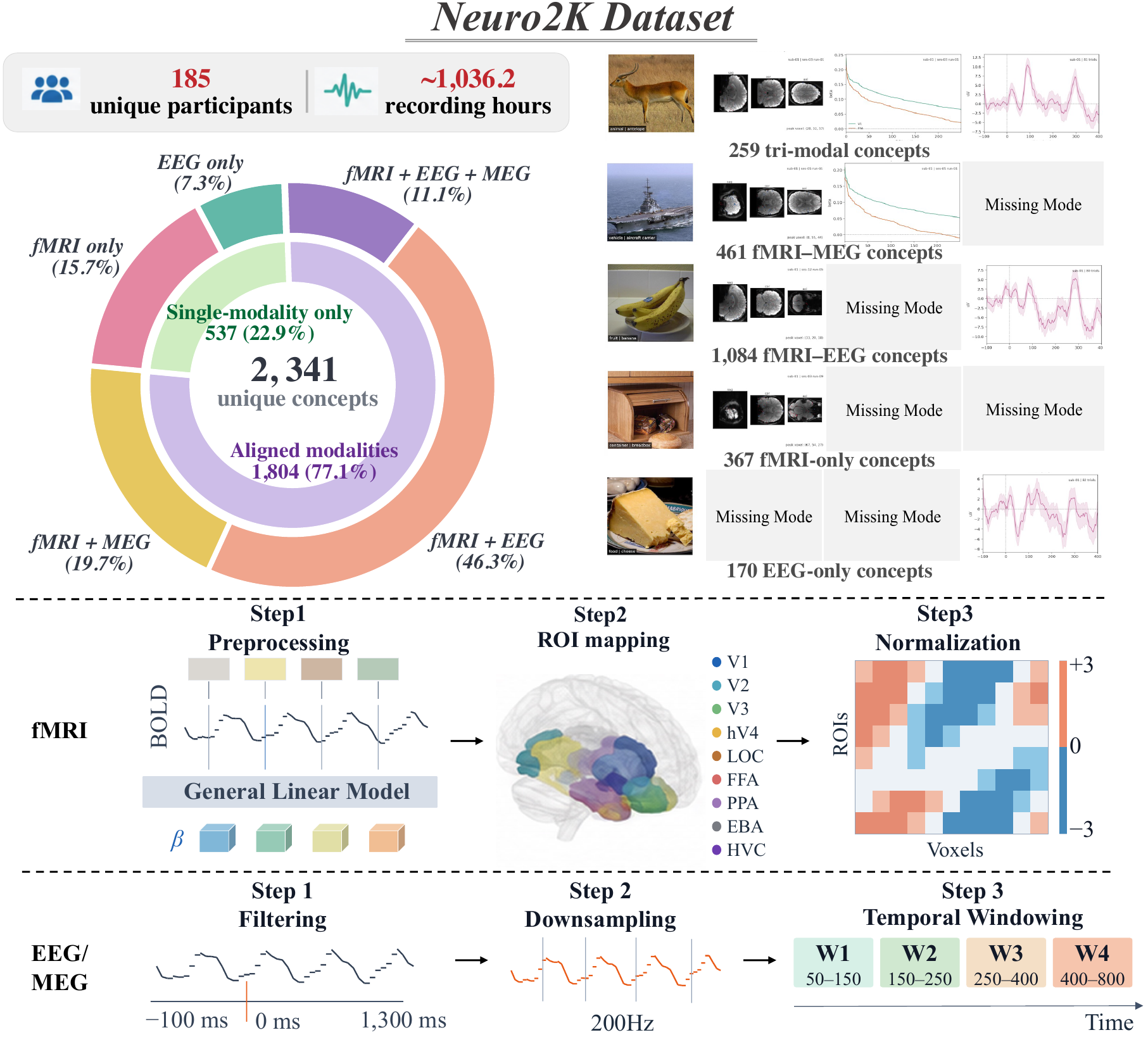}
    \caption{\textbf{Overview of the Neuro2K dataset construction and preprocessing pipeline.}
    Neuro2K contains 2,341 unique visual concepts from 185 participants,
    comprising approximately 1,036.2 recording hours across publicly available
    fMRI~\cite{horikawa2017generic,chang2019bold5000,
    allen2022massive,hebart2023thingsdata,gong2023nod,kay2008identifying},
    EEG~\cite{kaneshiro2015representational,spampinato2017deep,
    kumar2018envisioned,ahmed2021object,gifford2022large,
    grootswagers2022human,xu2024alljoined1,zheng2024eit1m,
    zhu2024eegimagenet,zhang2025nod},
    and MEG~\cite{hebart2023thingsdata,zhang2025nod} datasets.
    At the concept level, 1,804 concepts (77.1\%) are shared across
    multiple modalities, including 259 tri-modal fMRI--EEG--MEG concepts,
    1,084 fMRI--EEG concepts, and 461 fMRI--MEG concepts.
    The remaining 537 concepts (22.9\%) are single-modality observations,
    consisting of 367 fMRI-only and 170 EEG-only concepts.
    Representative examples illustrate the resulting concept-level alignment,
    where unavailable neural recordings are indicated as ``Missing Mode''.
    For fMRI, raw responses are first preprocessed and converted into
    trial-level beta estimates using a general linear model, followed by
    mapping voxel responses to a unified nine-region visual hierarchy
    (V1, V2, V3, hV4, LOC, FFA, PPA, EBA, and HVC) and voxel-wise normalization.
    For EEG and MEG, signals are filtered and epoched, baseline-corrected
    and downsampled to 200~Hz, and subsequently summarized into four
    temporal windows (50--150, 150--250, 250--400, and 400--800~ms).
    This harmonization preserves the modality-specific spatial and temporal
    structures while providing a common concept-level organization for
    multimodal neural decoding.
    Detailed statistics of the source datasets are reported in
    Tab.~\ref{tab:visual_neural_datasets}.}
    \label{fig:dataset}
\end{figure*}

\section{Related Work}

\subsection{Non-invasive Visual Decoding}

Non-invasive visual decoding aims to recover perceptual and semantic information from neural activity measured by fMRI, EEG, or MEG. Early fMRI studies demonstrated that distributed cortical responses encode visual categories and stimulus features~\cite{kay2008identifying}~\cite{miyawaki2008visual}~\cite{naselaris2011encoding}. With the development of deep visual representations and generative models, subsequent methods have achieved increasingly accurate visual retrieval and natural-image reconstruction~\cite{horikawa2017generic}~\cite{shen2019deep}~\cite{takagi2023high}~\cite{scotti2023reconstructing}~\cite{du2023bravl}. More recent studies have further extended fMRI decoding toward richer visual representations and high-fidelity generation, including 3D reconstruction and activation-based visual representation learning~\cite{gao2025mind3dpp}~\cite{nguyen2026bractive}. Recent cross-subject approaches further improve data efficiency by transferring representations across participants~\cite{wang2024mindbridge}~\cite{scotti2024mindeye2}~\cite{huo2024neuropictor}. Nevertheless, most fMRI decoders remain optimized for a specific output, such as retrieval or reconstruction.

EEG- and MEG-based methods exploit the high temporal resolution of electrophysiological recordings for visual recognition, retrieval, and generation~\cite{lawhern2018eegnet}~\cite{cichy2014resolving}~\cite{bai2024dreamdiffusion}~\cite{li2024eegvisual}~\cite{benchetrit2024brain}. Neural signals have also been decoded into linguistic descriptions, demonstrating that non-invasive recordings contain information beyond visual-category identity~\cite{tang2023semantic}~\cite{duan2023dewave}. As summarized in Fig.~\ref{fig:intro2}, representative non-invasive visual decoding methods have progressively expanded either the number of supported neural modalities or the diversity of decoding tasks. However, most existing approaches remain concentrated on a single neural modality and a limited set of tasks. Recent multimodal models typically support only a separate subset of visual decoding objectives. Consequently, progress across fMRI, EEG, and MEG has largely been achieved through modality-specific preprocessing, neural encoders, and task-dependent decoding pipelines rather than a shared representation and decoding architecture. This gap motivates a unified framework that simultaneously broadens both modality coverage and task coverage within a common model.

\subsection{Unified Multimodal Representation and Decoding}

Large-scale neural pretraining provides an alternative to designing independent models for every dataset and task. BIOT, LaBraM, and EEGPT learn transferable representations from heterogeneous biosignal or EEG datasets~\cite{yang2023biot}~\cite{jiang2024labram}~\cite{wang2024eegpt}. NeuroLM further connects EEG representations to a language-model interface and supports multiple EEG-related tasks within a shared architecture~\cite{jiang2024neurolm}. These studies demonstrate the potential of foundation-style neural modeling, but their input interfaces are primarily designed for electrophysiological signals and do not directly accommodate voxel-based fMRI.

Recent work has begun to unify multiple neural modalities. BrainOmni jointly models EEG and MEG within a common foundation-model architecture~\cite{xiao2025brainomni}, while BrainFLORA aligns EEG, MEG, and fMRI representations through modality-specific encoders and a shared visual-semantic space~\cite{li2025brainflora}. Related multimodal representation-learning approaches also align brain activity with visual and linguistic features to improve the semantic structure of decoded representations~\cite{du2023bravl}. BrainFLORA is the closest work to ours in multimodal coverage, but it primarily focuses on representation alignment and visual retrieval. Its reconstruction or language-generation capabilities are not jointly expressed through a common instruction-conditioned decoding backbone. More broadly, pretrained vision--language and generative models show that retrieval, language generation, and visual synthesis can be formulated through shared token interfaces~\cite{liu2024visual}~\cite{bagel}, providing a foundation for general-purpose brain decoding.

Existing studies typically address only one dimension of the unification problem, leaving the joint integration of heterogeneous neural modalities and diverse decoding objectives largely unexplored. Neural foundation models primarily focus on learning transferable neural representations to support multiple downstream tasks, but are generally restricted to a single electrophysiological modality. In contrast, multimodal brain decoding models seek to establish representational alignment across heterogeneous neural signals, yet typically accommodate only a limited set of decoding objectives. Consequently, modality heterogeneity and task heterogeneity are often addressed independently, limiting the development of a truly unified brain decoding framework. UniBraD bridges this gap by jointly addressing both dimensions within a common architecture. Specifically, UniBraD maps independently collected fMRI, EEG, and MEG signals into a unified brain-token interface while preserving modality-specific neural characteristics. Leveraging a shared generative backbone and an instruction-conditioned decoding mechanism, UniBraD jointly supports brain-to-image retrieval, image reconstruction, and caption generation, while further demonstrating its potential for instruction-guided brain-to-image editing. This design establishes a scalable foundation for integrating diverse neural modalities and extending brain decoding to broader perceptual and semantic tasks.

\begin{table}[t]
\centering
\caption{Summary of representative public brain decoding datasets.}
\label{tab:visual_neural_datasets}

\resizebox{\columnwidth}{!}{%
\begin{tabular}{cllccc}
\toprule
\textbf{Mod.} &
\textbf{Stimulus} &
\textbf{Dataset} &
\textbf{Subj.} &
\textbf{Class} &
\textbf{Hours} \\
\midrule

\multirow{10}{*}{EEG}
& --
& Stanford \cite{kaneshiro2015representational}
& 10 & 6 & 18 \\

& ImageNet
& ImageNet-EEG \cite{spampinato2017deep}
& 6 & 40 & 18 \\

& --
& Object \cite{kumar2018envisioned}
& 23 & 10 & $\sim$15 \\

& ImageNet
& Improved ImageNet-EEG \cite{ahmed2021object}
& 1 & 40 & 60 \\

& THINGS
& THINGS-EEG2 \cite{gifford2022large}
& 10 & 1854 & 10 \\

& THINGS
& THINGS-EEG1 \cite{grootswagers2022human}
& 50 & 1854 & 50 \\

& COCO
& Alljoined1 \cite{xu2024alljoined1}
& 8 & 960 & 60 \\

& CIFAR-10
& EIT-1M \cite{zheng2024eit1m}
& 5 & 10 & 40 \\

& ImageNet
& EEG-ImageNet \cite{zhu2024eegimagenet}
& 16 & 80 & 10 \\

& NOD
& NOD-EEG \cite{zhang2025nod}
& 19 & 1000 & 24 \\

\midrule

\multirow{6}{*}{fMRI}
& ImageNet
& GOD \cite{horikawa2017generic}
& 5 & 200 & 110 \\

& Mixed
& BOLD5000 \cite{chang2019bold5000}
& 4 & 250 & 80 \\

& COCO
& NSD \cite{allen2022massive}
& 8 & 80 & 320 \\

& THINGS
& THINGS-fMRI \cite{hebart2023thingsdata}
& 3 & 720 & 33 \\

& NOD
& NOD-fMRI \cite{gong2023nod}
& 30 & 1000 & 102 \\

& --
& Vim-1 \cite{kay2008identifying}
& 2 & 1870 & 13.2 \\

\midrule

\multirow{2}{*}{MEG}
& THINGS
& THINGS-MEG \cite{hebart2023thingsdata}
& 4 & 1854 & 48 \\

& NOD
& NOD-MEG \cite{zhang2025nod}
& 30 & 1000 & 25 \\

\bottomrule
\end{tabular}%
}

\vspace{2mm}
\begin{minipage}{\columnwidth}
\footnotesize
\textit{Note:} ``Subj.'' indicates the number of participants included in each dataset, while ``Class'' denotes the number of visual categories or concepts. ``Hours'' reports the approximate total recording duration provided by the original dataset or estimated from its experimental protocol. A dash (--) indicates that the stimulus source was not specified or does not correspond to a standard image dataset. ``Mixed'' denotes stimuli collected from multiple image sources, including ImageNet, SUN, and COCO. 
\end{minipage}
\vspace{-2mm}
\end{table}

\section{Neuro2K Dataset}
In this section, we first construct \textbf{Neuro2K} Dataset, a unified non-invasive brain-decoding resource that harmonizes six public fMRI datasets and two electrophysiological datasets through a common visual--semantic supervision interface. As summarized in Fig.~\ref{fig:dataset}, these datasets differ substantially in acquisition protocols, signal dimensionalities, spatial or sensor organizations, preprocessing procedures, and annotation availability~\cite{logothetis2008what}\cite{baillet2001electromagnetic}\cite{he2008multimodal}\cite{huster2012methods}. Moreover, because they were independently collected from different participants and experimental settings, direct trial-level correspondence across fMRI, EEG, and MEG is generally unavailable~\cite{allen2022massive}\cite{gifford2022large}\cite{hebart2023thingsdata}. Neuro2K therefore preserves the native spatial or temporal organization of each modality while associating neural observations with standardized stimulus-level supervision.
Let \(m\in\{\mathrm{fMRI},\mathrm{EEG},\mathrm{MEG}\}\) denote the neural modality. Neuro2K is organized as
\begin{equation}
    \mathcal{D}_{\mathrm{Neuro2K}}
=
\bigcup_{m}
\left\{
\left(
\widetilde{\mathbf{x}}_{i}^{(m)},
s_i,
\mathbf{e}_i,
\mathbf{y}_i,
\mathbf{c}_i
\right)
\right\}_{i=1}^{N_m},
\end{equation}
where $\widetilde{\mathbf{x}}{i}^{(m)}$ is the harmonized neural observation, $N_m$ denotes the number of neural
observations available for modality $m$, $s_i$ is the stimulus or visual-concept identifier, $\mathbf{e}_i$ is the visual-semantic target for retrieval, $\mathbf{y}_i$ is the image latent for reconstruction, and $\mathbf{c}_i$ is the textual target for caption generation.
This formulation standardizes the supervision interface rather than the raw neural measurements. The following paragraphs describe neural-signal harmonization, leakage-aware data partitioning, and visual-language supervision.

\subsection{Harmonization of fMRI, EEG and MEG}

\textbf{Harmonization of fMRI.} The fMRI component integrates NSD~\cite{allen2022massive}, NOD~\cite{gong2023nod}, THINGS-fMRI~\cite{hebart2023thingsdata}, Vim-1~\cite{kay2008identifying}, BOLD5000~\cite{chang2019bold5000}, and GOD~\cite{horikawa2017generic}. Together, these datasets contain 52 participants, 338,355 single-trial responses, and 80,322 unique visual stimuli. 
First, BOLD responses are represented as trial-level beta estimates following the response-estimation protocol of each source dataset and converted into a unified HDF5 representation containing neural responses, stimulus identifiers, subject metadata, data partitions, and ROI annotations. This step provides a consistent sample-level interface without requiring the original acquisition pipelines to be identical. Second, dataset-specific visual-cortex annotations are mapped to a shared nine-region hierarchy comprising V1, V2, V3, hV4, LOC, FFA, PPA, EBA, and HVC. This shared anatomical vocabulary establishes a common organizational level across datasets. Third, neural responses are normalized at dataset-appropriate statistical levels to reduce scale differences introduced by heterogeneous acquisition and response-estimation procedures. Specifically, we apply session-wise normalization to NSD and THINGS-fMRI, run-wise normalization to NOD, split-wise normalization to Vim-1, and voxel-wise normalization to BOLD5000 and GOD. Together, these operations standardize the organization and statistical scale of fMRI responses.

\textbf{Harmonization of EEG and MEG.} The electrophysiological component is constructed from THINGS-EEG2~\cite{gifford2022large} and THINGS-MEG~\cite{hebart2023thingsdata}. EEG recordings contain 63 channels sampled at 1,000~Hz. We band-pass filter the signals between 0.1 and 40~Hz, extract epochs from $-100$ to $1,300$~ms relative to stimulus onset, perform baseline correction using the $-100$ to 0~ms interval, and downsample the signals to 200~Hz. The MEG data contain preprocessed responses from 271 sensors sampled at 200~Hz over the same temporal interval.
To obtain a consistent temporal abstraction while preserving the dynamics of visual processing, both modalities are summarized over four temporal intervals: 50--150~ms, 150--250~ms, 250--400~ms, and 400--800~ms. These intervals approximately correspond to early perceptual, intermediate visual, category-related, and higher-level semantic processing stages~\cite{cichy2014resolving}. Responses are averaged within each interval, standardized within modality, and grouped according to their THINGS visual concepts. This procedure produces concept-level electrophysiological representations while retaining modality-specific sensor organizations.
EEG and MEG are linked through their THINGS concept identifiers rather than through trial-level neural correspondence. The two datasets provide 1,654 shared concepts. 

The download links for all datasets are provided here.\footnote{
\textbf{Dataset access:}
\textbf{EEG:}
\href{https://purl.stanford.edu/tc919dd5388}{Stanford},
\href{https://github.com/perceivelab/eeg_visual_classification}{ImageNet-EEG},
\href{https://www.kaggle.com/datasets/ignazio/kumars-eeg-imagined-speech}{Object},
\href{https://doi.org/10.21227/bc7e-6j47}{Improved ImageNet-EEG},
\href{https://osf.io/3jk45/}{THINGS-EEG2},
\href{https://openneuro.org/datasets/ds003825}{THINGS-EEG1},
\href{https://linktr.ee/alljoined1}{Alljoined1},
\href{https://eit-1m.github.io/EIT-1M/}{EIT-1M},
\href{https://github.com/Promise-Z5Q2SQ/EEG-ImageNet-Dataset}{EEG-ImageNet},
\href{https://openneuro.org/datasets/ds005811}{NOD-EEG};
\textbf{fMRI:}
\href{https://openneuro.org/datasets/ds001246}{GOD},
\href{https://bold5000-dataset.github.io/website/download.html}{BOLD5000},
\href{https://registry.opendata.aws/nsd/}{NSD},
\href{https://openneuro.org/datasets/ds004192}{THINGS-fMRI},
\href{https://openneuro.org/datasets/ds004496}{NOD-fMRI},
\href{https://download.crcns.org/vim-1}{Vim-1};
\textbf{MEG:}
\href{https://openneuro.org/datasets/ds004212}{THINGS-MEG},
\href{https://openneuro.org/datasets/ds005810}{NOD-MEG}.
}

\begin{figure*}
    \centering
    \includegraphics[width=\linewidth]{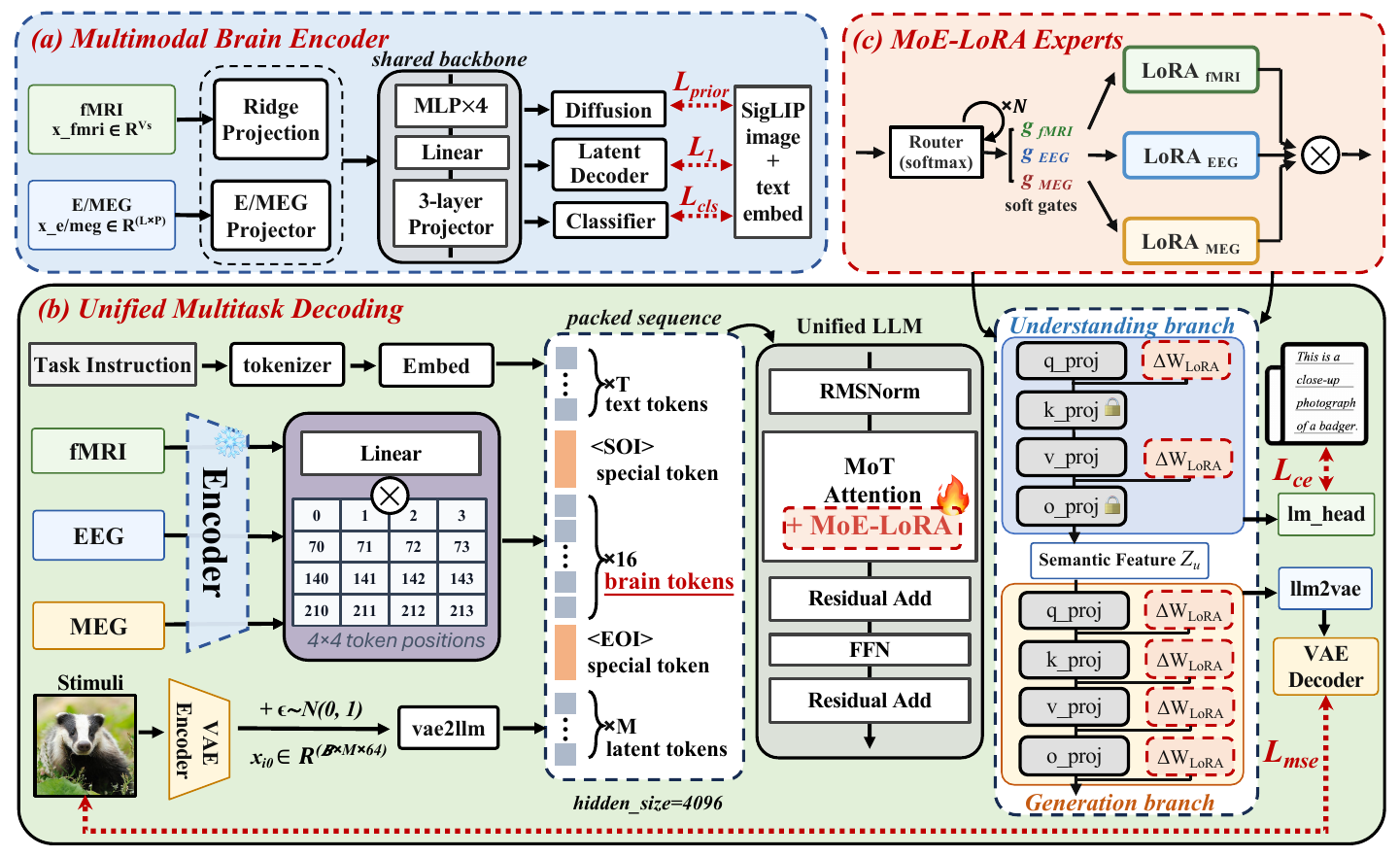}
    \caption{\textbf{Overview of the UniBraD framework.}
(a) The multimodal brain encoder maps heterogeneous
fMRI, EEG, and MEG observations into a common
visual--semantic representation space through
modality-specific neural projections.
(b) Modality-specific brain tokenizers with a common
architecture convert neural representations into
fixed-length brain-token sequences, which are packed
with task instructions and visual
latent tokens for unified multitask decoding.
The shared generative backbone supports semantic
understanding and visual generation through its
understanding and generation branches, respectively.
(c) Modality-aware routing activates the corresponding
LoRA experts within the attention projections,
enabling parameter-efficient modality specialization
while preserving the shared pretrained backbone.}
    \label{fig:methods}
\end{figure*}

\subsection{Leakage-aware data partitioning.}
Repeated neural responses to the same image must remain within the same data partition. Otherwise, trial-level random splitting may assign different repetitions of one stimulus to both training and evaluation sets. We retain official dataset partitions whenever available. Specifically, the NSD shared-1000 images are reserved for evaluation, THINGS-fMRI follows its official split, and GOD and Vim-1 retain their original split definitions~\cite{allen2022massive}\cite{hebart2023thingsdata}\cite{horikawa2017generic}\cite{kay2008identifying}. For NOD and BOLD5000, we construct reproducible stimulus-level partitions by holding out 10\% of the unique images. All neural responses associated with the same stimulus are consequently assigned to the same partition.
The split operation is performed before constructing visual and language targets. This ordering prevents pretrained image embeddings, captions, or latent representations derived from repeated stimuli from introducing cross-partition leakage.

\subsection{Unified visual and language supervision}
We associate neural observations with three complementary forms of supervision. First, pretrained SigLIP embeddings provide a modality-independent semantic target for retrieval. Second, all stimulus images are converted to RGB, resized to $512\times512$, and encoded using the SigLIP encoder~\cite{bagel}. The resulting latent representation is divided into 1,024 visual tokens with 64 dimensions for image-generation supervision. Third, language supervision is provided by human-written captions when available and by BLIP-2-generated descriptions otherwise. NSD images use their corresponding COCO captions through the NSD-to-COCO mapping~\cite{allen2022massive}.
Because annotation availability differs across source datasets, Neuro2K defines task-specific subsets rather than requiring every neural sample to contain every supervision type. The retrieval subset requires a neural observation and its visual-semantic embedding. The reconstruction subset additionally requires an available stimulus image and VAE latent. The caption subset requires a valid textual description. For EEG and MEG, requiring concept-level neural representations, visual latents, and captions yields 633 concepts for generation-oriented training.

In summary, Neuro2K provides a unified foundation for multimodal brain decoding across fMRI, EEG, and MEG by harmonizing heterogeneous datasets without forcing their neural measurements into an identical representation. It preserves modality-specific spatial and temporal structures while standardizing stimulus indexing, data partitioning, and visual--language supervision under a shared interface. Importantly, Neuro2K does not require trial-level correspondence or recordings from the same participants across modalities; instead, independently collected neural observations are linked through shared visual concepts and semantic supervision. This design enables heterogeneous datasets to be jointly utilized for retrieval, reconstruction, and caption generation, providing a scalable basis for training and evaluating unified multimodal and multitask brain-decoding models.

\section{Methodology}

\subsection{Formulation and Overview}

To build a unified decoder for heterogeneous neural modalities and multiple decoding tasks, the central problem is to determine \emph{what should be shared} across fMRI, EEG, and MEG while preserving modality-specific neural information. These signals differ substantially in acquisition mechanism, spatial or temporal organization, signal dimensionality, and noise characteristics, while datasets from different modalities are typically collected independently without trial-level correspondence. To address these challenges, we formulate multimodal brain decoding around shared visual--semantic supervision rather than direct correspondence between raw neural measurements. Based on this formulation, we develop \textbf{UniBraD},
which progressively unifies heterogeneous neural signals
through three coordinated components, as illustrated in
Fig.~\ref{fig:methods}: 
\textbf{(1) a multimodal brain encoder} that preserves
modality-specific neural characteristics while aligning
heterogeneous observations with a common visual--semantic
space;
\textbf{(2) a unified multitask decoding framework}
that adopts a common brain-tokenizer architecture with
independently trained modality-specific parameters and
performs instruction-conditioned understanding and generation;
and \textbf{(3) a modality-aware routed LoRA mechanism}
that integrates modality-specific low-rank adaptations
into a common pretrained generative backbone.

\noindent\textbf{Problem formulation.}
Let the neural modality be denoted by
\(m\in\{\mathrm{fMRI},\mathrm{EEG},\mathrm{MEG}\}\),
and let \(\mathbf{x}^{(m)}_i\) denote the \(i\)-th neural observation from modality \(m\).
Each training instance is formulated as
\begin{equation}
\mathcal{D}^{(m)}_i
=
\left(
\mathbf{x}^{(m)}_i,
\mathbf{I}_i,
\mathbf{y}_i,
\mathbf{c}_i
\right),
\end{equation}
where
\(\mathbf{I}_i\in\mathbb{R}^{H\times W\times 3}\)
denotes the associated RGB visual stimulus, with \(H\) and \(W\) representing the image height and width, respectively.
Its latent visual representation is obtained using a pretrained VAE encoder:
\begin{equation}
\mathbf{y}_i
=
E_{\mathrm{VAE}}(\mathbf{I}_i),
\end{equation}
and
\(\mathbf{c}_i=(c_{i,1},\ldots,c_{i,T_i})\)
denotes the corresponding textual description containing \(T_i\) tokens.

\noindent\textbf{Shared visual--semantic supervision.}
Instead of requiring one-to-one correspondence between fMRI, EEG, and MEG recordings, we regard heterogeneous neural signals as different observations associated with a common perceptual and semantic space.
Neural measurements collected from different subjects, datasets, or modalities can therefore contribute to the same model as long as they are paired with compatible visual or semantic supervision.
This formulation avoids directly aligning physically incompatible raw neural signals and provides a common basis for learning shared representations from independently collected datasets.

\subsection{Multimodal Brain Encoder}

A unified brain decoder first requires a common representation of neural inputs, but directly forcing fMRI, EEG, and MEG into the same raw format would discard the modality-specific structures that make each signal informative. We therefore standardize the \emph{abstraction level} of heterogeneous neural signals rather than their physical measurements. Specifically, UniBraD introduces modality-specific neural stems that transform heterogeneous observations into sequences of grouped neural units with a shared feature width, while retaining the spatial organization of fMRI and the spatiotemporal organization of EEG and MEG. This produces a common neural abstraction for the
subsequent brain tokenizers, which adopt a common
tokenization design while maintaining independently
trained modality-specific parameters.

\noindent\textbf{Why raw signal unification is insufficient.}
The three modalities encode neural activity through fundamentally different physical organizations.
fMRI is represented by spatially distributed voxel responses, whereas EEG and MEG measure temporally varying electrophysiological activity over sensor arrays.
Their raw dimensionalities, spatial layouts, and temporal structures are therefore inherently different.
Simply concatenating, resizing, or directly projecting these raw measurements into an identical representation would discard useful modality-specific structures and make the learned representation sensitive to dataset-dependent acquisition settings.

\noindent\textbf{Common neural abstraction.}
To make independently collected unimodal datasets jointly usable, we organize neural observations according to their associated visual concepts, stimulus categories, and semantic annotations rather than requiring direct correspondence between raw recordings.
For each modality, a modality-specific neural stem \(S_m(\cdot)\) transforms the raw neural observation into
\begin{equation}
\mathbf{U}^{(m)}
=
S_m\!\left(\mathbf{x}^{(m)}\right)
\in
\mathbb{R}^{G_m\times D_s},
\end{equation}
where \(G_m\) denotes the number of grouped neural units for modality \(m\), and \(D_s\) is the shared feature width.
Thus, all modalities are represented as sequences of neural features with the same channel dimension, while the number and organization of neural units remain modality-dependent.

\noindent\textbf{Structure-preserving modality-specific stems.}
For fMRI, voxel responses are grouped according to standardized cortical regions of interest (ROIs), and voxel-level activity is projected into anatomically organized neural units.
This operation reduces subject- and dataset-dependent voxel dimensionality while retaining the functional organization of the visual cortex.

For EEG and MEG, neural responses are organized according
to their respective sensor layouts and temporal
characteristics, followed by modality projections
that map the preprocessed measurements into compact neural representations.

\noindent\textbf{From heterogeneous units to a shared interface.}
The purpose of the modality-specific stems is not to make fMRI, EEG, and MEG physically identical.
Instead, they restrict modality-dependent signal processing to the front end and expose every neural observation through the common representation
\(\mathbf{U}^{(m)}\in\mathbb{R}^{G_m\times D_s}\).
However, \(G_m\) remains modality-dependent because the number of cortical regions, sensors, and temporal units differs across modalities.
A further mechanism is therefore required to transform these variable-format representations into a fixed interface for a shared decoder.
This motivates the unified brain tokenizer introduced next.

\subsection{Modality-aware routed LoRA mechanism}

Given heterogeneous neural representations, the key
challenge is to establish a common decoding architecture
while preserving modality-specific neural characteristics.
UniBraD addresses this challenge by separating
\emph{architectural unification} from
\emph{parameter specialization}.
Specifically, the model consists of a common brain-tokenizer
architecture, a shared pretrained multimodal generative
backbone, and modality-specific LoRA experts integrated
through a routing mechanism.
The brain tokenizers follow a common tokenization design
but maintain independently trained parameters for fMRI,
EEG, and MEG, thereby providing a standardized neural
interface for the downstream backbone.
The modality-aware router further controls the contribution
of the corresponding LoRA experts within the common
generative architecture.

\noindent\textbf{Architecturally shared brain tokenizer.}
To establish a common interface for heterogeneous neural
modalities, we adopt a shared tokenization architecture
that converts modality-specific neural representations
into fixed-length brain-token sequences.
Importantly, the tokenizer is shared at the architectural
level rather than the parameter level, allowing each
modality to retain its independently learned neural
representations.

Given a neural observation $\mathbf{x}^{(m)}$ from
modality $m$, the corresponding brain encoder produces
a compact representation in the common visual--semantic
space:
\begin{equation}
\mathbf{h}^{(m)}
= E_m(\mathbf{x}^{(m)};\theta_m)
\in \mathbb{R}^{D}.
\end{equation}
Here, $E_m$ denotes the modality-specific brain encoder
with independently trained parameters $\theta_m$,
and $D$ denotes the common feature dimension.

We then employ a linear token expansion module to
transform the compact neural representation into a
sequence of brain tokens:
\begin{equation}
\mathbf{Z}^{(m)}
=
\mathrm{Reshape}_{K\times D}
\left(
\mathbf{h}^{(m)}W_{\mathrm{tok}}^{(m)}
+\mathbf{b}_{\mathrm{tok}}^{(m)}
\right).
\end{equation}
Here,
$W_{\mathrm{tok}}^{(m)}\in\mathbb{R}^{D\times KD}$
and $\mathbf{b}_{\mathrm{tok}}^{(m)}\in\mathbb{R}^{KD}$
denote the modality-specific tokenization parameters,
and $K$ denotes the number of brain tokens.
In our implementation, we set $K=16$ and $D=1152$.

Although the tokenization operation and output dimensions
are identical across fMRI, EEG, and MEG, the corresponding
parameters are optimized independently for each modality.
Consequently, heterogeneous neural observations are
represented through a common brain-token interface
without enforcing parameter sharing across modality-specific
tokenizers.

\noindent\textbf{Common multimodal generative backbone.}
Once heterogeneous neural signals have been converted into
a common brain-token format, they can be processed by
the same pretrained generative architecture.
Specifically, the brain tokens are projected into the
language-model embedding space through the frozen visual
connector, followed by the addition of positional
embeddings:
\begin{equation}
\mathbf{H}^{(m)}
=
F_{\mathrm{con}}(\mathbf{Z}^{(m)})
+\mathbf{P}_{\mathrm{LLM}}.
\label{eq:brain_connector}
\end{equation}
Here, $F_{\mathrm{con}}(\cdot)$ denotes the pretrained
visual connector, and
$\mathbf{P}_{\mathrm{LLM}}\in\mathbb{R}^{K\times D_{\mathrm{LLM}}}$
denotes the positional embeddings corresponding to a
$4\times4$ virtual visual-token grid, where
$D_{\mathrm{LLM}}$ is the hidden dimension of the
generative backbone.

The resulting brain tokens are packed together with
textual instructions and, when required, noisy visual
latent tokens, enabling the common generative architecture
to support both semantic understanding and visual
generation.



\noindent\textbf{Why modality specialization is still necessary.}
Although a fully shared backbone maximizes parameter sharing, fMRI, EEG, and MEG retain distinct statistical characteristics even after being transformed into unified brain tokens.
Using exactly the same parameterization for all modalities may therefore limit modality-specific adaptation.
Conversely, training an independent generator for each modality would substantially increase model size and eliminate the benefits of model sharing.
We address this trade-off through modality-aware low-rank expert adaptation.

\noindent\textbf{Modality-specific LoRA experts.}
Although a common pretrained generative backbone provides
a unified decoding architecture, heterogeneous neural
modalities still exhibit distinct statistical properties
after tokenization.
We therefore introduce modality-specific low-rank
adaptations to preserve their complementary neural
characteristics without independently fine-tuning the
entire backbone.

For a pretrained attention projection
$W_{\ell,0}\in\mathbb{R}^{d_{\mathrm{out}}\times d_{\mathrm{in}}}$
at layer $\ell$, we introduce a separate LoRA expert
for each neural modality $m$:
\begin{equation}
\Delta W_{\ell}^{(m)}
=
\frac{\alpha}{r}
B_{\ell}^{(m)}A_{\ell}^{(m)},
\end{equation}
where
$A_{\ell}^{(m)}\in\mathbb{R}^{r\times d_{\mathrm{in}}}$
and
$B_{\ell}^{(m)}\in\mathbb{R}^{d_{\mathrm{out}}\times r}$
are independently trained low-rank matrices,
$r$ is the adaptation rank, and $\alpha$ is the
scaling factor.

As illustrated in Fig.~\ref{fig:methods}(b),
LoRA experts are injected into the query and value
projections of the understanding branch and the query,
key, value, and output projections of the generation
branch.
The pretrained attention weights remain frozen, while
the modality-specific low-rank parameters are optimized
to accommodate heterogeneous neural representations.
We set $r=16$ and $\alpha=32$ in our implementation.

\noindent\textbf{Modality-aware expert routing.}
To integrate independently trained LoRA experts into
the common generative architecture, we introduce a
modality-aware routing mechanism that selects the
low-rank adaptation associated with the neural
modality.

Formally, given an input modality $m$, the routing
gate for expert $k$ is defined as
\begin{equation}
g_k^{(m)}=\mathbb{I}[k=m],
\end{equation}
where
$k\in\{\mathrm{fMRI},\mathrm{EEG},\mathrm{MEG}\}$
indexes the modality-specific LoRA experts and
$\mathbb{I}[\cdot]$ denotes the indicator function.

The effective attention projection is formulated as
\begin{equation}
W_{\ell}^{(m)}
=
W_{\ell,0}
+
\sum_{k}g_k^{(m)}\Delta W_{\ell}^{(k)}.
\end{equation}

This routing mechanism activates the corresponding
modality-specific LoRA expert while retaining the
common pretrained backbone.
In practice, the routing is implemented by selecting
the modality-specific encoder and adaptation checkpoint
according to the input modality.

\noindent\textbf{Staged optimization.}
We optimize the architecture in two stages to progressively establish a stable neural interface and modality-aware decoding capability.
In the first stage, the modality-specific neural stems and shared tokenizer are trained to map heterogeneous neural observations into the common visual--semantic representation space.
This stage establishes a stable mapping from modality-dependent neural inputs to the fixed brain-token interface.

In the second stage, the pretrained generative backbone is kept mostly frozen, while the MoE--LoRA expert branches and routing network are jointly optimized.
This strategy preserves the generative knowledge encoded by the pretrained backbone while allowing parameter-efficient adaptation to the distinct statistics of fMRI, EEG, and MEG.

Overall, the unified architecture explicitly separates three complementary roles:
the modality-specific stems preserve the native structure of neural measurements,
the shared tokenizer establishes a modality-independent brain-token interface,
and MoE--LoRA introduces lightweight specialization within the shared decoding backbone.
Once modality heterogeneity has been handled at the representation and model levels, the remaining challenge is to express multiple decoding objectives through the same architecture.

\subsection{Unified Multitask Decoding Framework}

Although the unified architecture provides a common neural representation across modalities, retrieval, image reconstruction, and caption generation fundamentally differ in their required outputs and learning objectives. Constructing an independent neural pathway for every decoding task would reintroduce task-specific fragmentation and undermine the goal of a unified model. We therefore formulate brain decoding as an instruction-conditioned multitask learning problem, in which the brain-token representation and backbone are shared across tasks, while an instruction specifies the required decoding behavior. Based on this interface, UniBraD supports three complementary task families: semantic alignment for retrieval, latent-space visual generation for image reconstruction, and autoregressive language modeling for caption generation.

\noindent\textbf{Instruction-conditioned task interface.}
Let \(p_q\) denote the instruction associated with decoding task \(q\).
Given the backbone-compatible neural representation
$H^{(m)}$ obtained in Eq.~\eqref{eq:brain_connector},
the shared model then produces the task-dependent output:
\begin{equation}
\hat{\mathbf{o}}^{(m,q)}
=
G\!\left(
\mathbf{H}^{(m)},
p_q
\right).
\end{equation}
The neural representation remains unchanged across decoding tasks, while \(p_q\) specifies how the shared backbone should interpret and decode the neural information.
This design separates \emph{what perceptual information is represented} in the brain tokens from \emph{what output is requested} from the model.

\noindent\textbf{Parameter-efficient modality and task adaptation.}
Directly maintaining separate parameters for each neural modality or decoding task would substantially increase the model size and limit scalability as new modalities or objectives are introduced. We therefore adopt a MoE--LoRA design that keeps the shared backbone frozen or largely shared while injecting a small number of low-rank trainable parameters into selected transformations. Multiple lightweight LoRA experts capture modality- and task-dependent variations, while a routing mechanism selectively activates only a subset of experts for each input. Consequently, specialization is achieved without introducing independent modality- and task-specific networks. This sparse parameterization substantially reduces the number of task-dependent trainable parameters and allows UniBraD to accommodate additional modalities and decoding objectives through lightweight adaptation while preserving a common neural representation and decoding backbone.

\noindent\textbf{Semantic alignment for retrieval.}
Retrieval requires the neural representation to capture discriminative semantic information that can be directly compared with candidate visual or textual representations.
We first aggregate the brain tokens into a global neural representation:
\begin{equation}
\mathbf{b}^{(m)}
=
\mathrm{Pool}
\left(
\mathbf{Z}^{(m)}
\right).
\end{equation}
The corresponding visual and textual semantic targets are extracted using pretrained encoders:
\begin{equation}
\mathbf{s}_{\mathrm{img}}
=
E_{\mathrm{vis}}(\mathbf{I}),
\qquad
\mathbf{s}_{\mathrm{text}}
=
E_{\mathrm{text}}(\mathbf{c}),
\end{equation}
where
\(E_{\mathrm{vis}}(\cdot)\)
and
\(E_{\mathrm{text}}(\cdot)\)
denote the pretrained visual and textual encoders, respectively.

The semantic alignment objective is formulated as
\begin{equation}
\mathcal{L}_{\mathrm{sem}}
=
\lambda_{\mathrm{img}}
\mathcal{L}_{\mathrm{img}}
+
\lambda_{\mathrm{text}}
\mathcal{L}_{\mathrm{text}},
\end{equation}
where
\(\mathcal{L}_{\mathrm{img}}\)
and
\(\mathcal{L}_{\mathrm{text}}\)
are symmetric contrastive objectives defined over matched brain--image and brain--text pairs within a minibatch.
Through this objective, neural observations from all three modalities are aligned with a common semantic space, allowing retrieval to be performed.

\begin{table*}[t]
\centering
\caption{Multimodal retrieval performance (\%) on the THINGS-EEG2, THINGS-MEG and THINGS-fMRI datasets. The best result for each metric
is highlighted in \textbf{bold}.}
\label{tab:retrieval_full}

\fontsize{9.5}{11}\selectfont
\setlength{\tabcolsep}{3pt}
\resizebox{\textwidth}{!}{%
\begin{tabular}{lccccc|ccccc|ccccc}
\toprule
& \multicolumn{5}{c}{THINGS-EEG2}
& \multicolumn{5}{c}{THINGS-MEG}
& \multicolumn{5}{c}{THINGS-fMRI} \\
\cmidrule(lr){2-6}\cmidrule(lr){7-11}\cmidrule(lr){12-16}
Model
& 2-way & 4-way & 10-way & 200-way & 200-way
& 2-way & 4-way & 10-way & 200-way & 200-way
& 2-way & 4-way & 10-way & 100-way & 100-way \\
& Top-1 & Top-1 & Top-1 & Top-1 & Top-5
& Top-1 & Top-1 & Top-1 & Top-1 & Top-5
& Top-1 & Top-1 & Top-1 & Top-1 & Top-5 \\
\midrule
NICE~\cite{song2024decoding}
& 90.10 & 77.15 & 57.15 & 13.80 & 35.80
& 60.62 & 39.62 & 20.87 & 2.50 & 7.88
& 87.00 & 74.67 & 55.00 & 22.00 & 51.00 \\
EEGNetV4~\cite{lawhern2018eegnet}
& 88.15 & 77.05 & 59.10 & 12.15 & 35.85
& 71.13 & 48.63 & 29.38 & 3.88 & 11.88
& 86.00 & 74.67 & 55.33 & 18.00 & 44.67 \\
B.D.~\cite{benchetrit2024brain}
& 90.05 & 76.85 & 55.85 & 12.45 & 34.15
& 62.12 & 35.50 & 17.63 & 1.88 & 6.50
& 72.67 & 58.33 & 38.00 & 6.67 & 26.00 \\
MindEye2~\cite{scotti2024mindeye2}
& 90.25 & 79.85 & 64.30 & 17.35 & 43.65
& 64.25 & 40.25 & 20.37 & 2.13 & 8.38
& 92.00 & 80.33 & 64.33 & 21.33 & 60.33 \\
UMBRAE~\cite{xia2024umbrae}
& 66.50 & 41.95 & 21.85 & 2.90 & 10.00
& 61.75 & 35.50 & 16.63 & 2.00 & 6.50
& 85.67 & 70.67 & 50.67 & 16.67 & 42.67 \\
ATM-S~\cite{li2024eegvisual}
& 93.35 & 83.70 & 68.60 & 19.70 & 48.60
& 77.00 & 59.25 & 38.88 & 6.25 & 20.12
& 92.67 & 81.67 & 65.33 & 24.00 & 55.33 \\
CognitionCapturer~\cite{zhang2025cognitioncapturer}
& 92.90 & 84.00 & 67.85 & 20.50 & 50.70
& 67.88 & 47.63 & 23.57 & 2.38 & 10.37
& 86.67 & 73.00 & 55.33 & 20.67 & 48.00 \\
MindBridge~\cite{wang2024mindbridge}
& 89.10 & 75.35 & 57.45 & 15.00 & 39.15
& 64.88 & 40.12 & 20.13 & 1.87 & 7.37
& 88.33 & 73.33 & 55.67 & 16.67 & 54.33 \\
WAVE~\cite{wang2024decoding}
& 89.40 & 75.85 & 58.80 & 15.00 & 39.05
& 67.50 & 44.75 & 24.00 & 3.00 & 11.38
& 88.67 & 71.67 & 52.33 & 20.33 & 45.33 \\
MB2C~\cite{wei2024mb2c}
& 85.20 & 70.25 & 49.65 & 10.20 & 29.85
& 61.75 & 33.25 & 17.00 & 1.25 & 5.50
& 84.67 & 69.00 & 49.67 & 18.67 & 42.33 \\
\midrule
BrainFLORA-uni~\cite{li2025brainflora}
& 95.55 & 86.90 & 73.45 & 25.35 & 57.30
& 81.75 & 64.50 & 46.62 & 8.00 & 24.38
& 91.33 & 79.00 & 63.00 & 26.33 & 57.33 \\
BrainFLORA-multi~\cite{li2025brainflora}
& 94.05 & 87.30 & 73.15 & 25.05 & 56.35
& 80.50 & 61.88 & 39.75 & 6.88 & 23.38
& 92.33 & 84.67 & 70.67 & 28.33 & 63.33 \\
\midrule
\textbf{UniBraD (Ours)}
& \textbf{97.06} & \textbf{92.50} & \textbf{83.54} & \textbf{38.55} & \textbf{71.50}
& \textbf{88.74} & \textbf{75.27} & \textbf{57.26} & \textbf{14.75} & \textbf{38.00}
& \textbf{99.20} & \textbf{97.67} & \textbf{93.94} & \textbf{75.33} & \textbf{94.33} \\
\bottomrule
\end{tabular}%
}
\end{table*}

\noindent\textbf{Image reconstruction through flow matching.}
For visual reconstruction, the objective is to recover the visual stimulus represented by the neural observation.
The model is conditioned on the instruction
\begin{equation}
p_{\mathrm{gen}}
=
\text{``Generate the image from this brain activity.''}.
\end{equation}
Let
\(\mathbf{y}\)
denote the clean VAE latent of the target image,
\(\boldsymbol{\epsilon}\)
denote Gaussian noise, and
\(t\in[0,1]\)
denote a sampled interpolation timestep.
The noisy latent is constructed as
\begin{equation}
\tilde{\mathbf{y}}_t
=
(1-t)\mathbf{y}
+
t\boldsymbol{\epsilon}.
\end{equation}

Conditioned on the noisy latent, timestep, brain tokens, and task instruction, the image-generation pathway predicts the latent velocity:
\begin{equation}
\hat{\mathbf{v}}_{\theta}
=
G_{\mathrm{img}}
\left(
\tilde{\mathbf{y}}_t,
t,
\mathbf{Z}^{(m)},
p_{\mathrm{gen}}
\right).
\end{equation}
The reconstruction objective is defined as
\begin{equation}
\mathcal{L}_{\mathrm{gen}}
=
\left\|
\hat{\mathbf{v}}_{\theta}
-
\left(
\boldsymbol{\epsilon}
-
\mathbf{y}
\right)
\right\|_2^2.
\end{equation}
This flow-matching objective trains the shared image-generation pathway to recover visual content from the same brain-token representation used for semantic alignment.
Modality-dependent differences are therefore handled through the unified neural interface and lightweight adaptation rather than independent image generators.

\noindent\textbf{Autoregressive language generation.}
Caption generation requires the neural representation to preserve high-level concepts and semantic relations that can be expressed in natural language.
We condition the model on the instruction
\begin{equation}
p_{\mathrm{cap}}
=
\text{``Describe the visual content of this brain activity.''}.
\end{equation}
Given the target caption
\(\mathbf{c}=(c_1,\ldots,c_T)\),
the autoregressive language objective is
\begin{equation}
\mathcal{L}_{\mathrm{cap}}
=
-
\sum_{t=1}^{T}
\log
p_{\theta}
\left(
c_t
\mid
c_{<t},
\mathbf{Z}^{(m)},
p_{\mathrm{cap}}
\right).
\end{equation}
This objective encourages the brain tokens to preserve semantic concepts and relationships required for natural-language description.
Because image reconstruction and caption generation are conditioned on the same neural representation, both objectives jointly encourage the brain-token space to retain complementary perceptual and semantic information rather than relying on independent task-specific neural pipelines.

\noindent\textbf{Unified multitask optimization.}
The three decoding objectives are jointly optimized through
\begin{equation}
\mathcal{L}
=
\lambda_1\mathcal{L}_{\mathrm{sem}}
+
\lambda_2\mathcal{L}_{\mathrm{gen}}
+
\lambda_3\mathcal{L}_{\mathrm{cap}},
\end{equation}
where
\(\lambda_1\),
\(\lambda_2\), and
\(\lambda_3\)
control the relative contributions of semantic alignment, image reconstruction, and language generation, respectively.

At inference time, retrieval is performed by measuring semantic similarity between the pooled neural representation
\(\mathbf{b}^{(m)}\)
and candidate image or text embeddings, whereas image reconstruction and caption generation are activated through their corresponding task instructions.
The same instruction-conditioned interface can be extended to additional decoding behaviors by introducing new instructions and corresponding output objectives while retaining the shared neural tokenizer and generative backbone.

\noindent\textbf{Brain-guided image editing.} Beyond reconstructing the perceived stimulus, a unified brain decoder should also support controllable manipulation of the decoded visual content according to user instructions. We therefore extend the same instruction-conditioned interface to brain-guided image editing, where the neural representation specifies the perceptual content to be preserved and an additional textual instruction specifies how that content should be modified. Let \(p_{\mathrm{edit}}\) denote an editing instruction, such as changing the visual style, object attribute, or scene appearance. Given the brain-token representation \(\mathbf{Z}^{(m)}\), the model generates an edited visual output as \begin{equation} \hat{\mathbf{I}}_{\mathrm{edit}} = G_{\mathrm{edit}} \left( \mathbf{Z}^{(m)}, p_{\mathrm{edit}} \right), \end{equation} where \(G_{\mathrm{edit}}\) denotes the image-generation pathway conditioned jointly on the decoded neural content and the editing instruction. Unlike image reconstruction, which aims to recover the original stimulus as faithfully as possible, image editing explicitly decomposes the generation condition into \emph{content inferred from brain activity} and \emph{modification specified by language}. The former constrains the generated image to remain semantically consistent with the perceived content, while the latter controls the desired transformation. During generation, the editing instruction is incorporated into the same conditional visual-generation process used for reconstruction. Given a noisy latent \(\tilde{\mathbf{y}}_t\), the editing pathway predicts \begin{equation} \hat{\mathbf{v}}_{\theta}^{\mathrm{edit}} = G_{\mathrm{img}} \left( \tilde{\mathbf{y}}_t, t, \mathbf{Z}^{(m)}, p_{\mathrm{edit}} \right). \end{equation} Thus, reconstruction and editing share the neural tokenizer and image-generation backbone, differing primarily in their task instructions and generation conditions. This formulation allows UniBraD to support controllable brain-guided visual manipulation without introducing an additional modality-specific neural encoder or an independent task-specific backbone.

\begin{table*}[t]
\centering
\caption{
Comparison of image reconstruction performance across fMRI, EEG, and MEG.
The best result for each metric within each modality is highlighted in
\textbf{bold}. $\uparrow$ and $\downarrow$ indicate that higher and lower
values are better, respectively.
}
\label{tab:multimodal_image_reconstruction_comparison}

\setlength{\tabcolsep}{14pt}
\renewcommand{\arraystretch}{1.12}
    
{\fontsize{8}{9}\selectfont

\begin{tabular}{@{}llcccccc@{}}

\toprule

\multirow{2}{*}{\textbf{Modality}}
& \multirow{2}{*}{\textbf{Methods}}
& \multicolumn{3}{c}{\textbf{Low-level}}
& \multicolumn{3}{c}{\textbf{High-level}} \\

\cmidrule(lr){3-5}
\cmidrule(lr){6-8}

&
& \mbox{\textbf{SSIM} $\uparrow$}
& \mbox{\textbf{AlexNet(2)} $\uparrow$}
& \mbox{\textbf{AlexNet(5)} $\uparrow$}
& \mbox{\textbf{Inception} $\uparrow$}
& \mbox{\textbf{CLIP} $\uparrow$}
& \mbox{\textbf{SwAV} $\downarrow$} \\

\midrule


& BrainFLORA \cite{li2025brainflora}
& \textbf{0.3480}
& 0.5950
& 0.6220
& \textbf{0.6040}
& 0.5760
& 0.6610 \\

\multirow{-2}{*}{fMRI}
& \textbf{UniBraD (Ours)}
& 0.3216
& \textbf{0.5951}
& \textbf{0.6672}
& 0.6034
& \textbf{0.6549}
& \textbf{0.6513} \\

\midrule


& BrainFLORA \cite{li2025brainflora}
& 0.3600
& 0.6530
& 0.7080
& 0.6070
& 0.6350
& 0.6250 \\

& ATM-S \cite{li2024eegvisual}
& 0.3450
& \textbf{0.7760}
& \textbf{0.8660}
& 0.7340
& \textbf{0.7860}
& 0.5820 \\

\multirow{-3}{*}{EEG}
& \textbf{UniBraD (Ours)}
& \textbf{0.3662}
& 0.7066
& 0.8045
& \textbf{0.7378}
& 0.7661
& \textbf{0.5793} \\

\midrule


& BrainFLORA \cite{li2025brainflora}
& 0.2610
& 0.5450
& 0.5950
& 0.5530
& 0.5860
& 0.6880 \\

& ATM-S \cite{li2024eegvisual}
& 0.3400
& 0.6130
& 0.6720
& 0.6190
& 0.6030
& 0.6510 \\

\multirow{-3}{*}{MEG}
& \textbf{UniBraD (Ours)}
& \textbf{0.3542}
& \textbf{0.6354}
& \textbf{0.7096}
& \textbf{0.6778}
& \textbf{0.7149}
& \textbf{0.6133} \\

\bottomrule

\end{tabular}

}
\end{table*}

\begin{figure*}[!ht]
    \centering
    \includegraphics[width=\linewidth]{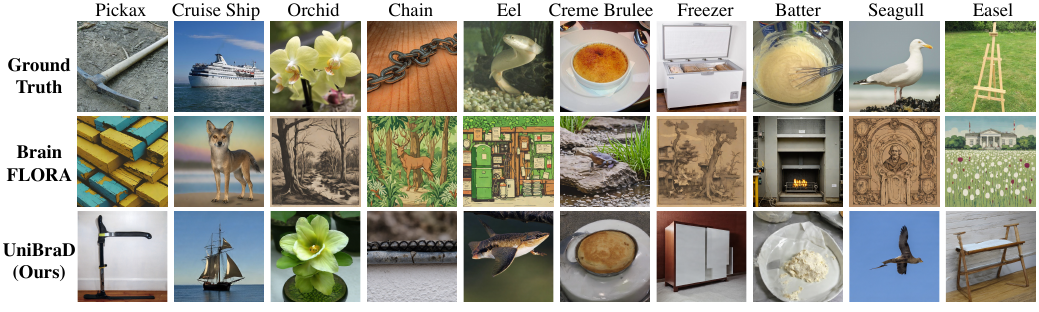}
    \caption{Qualitative comparison of image reconstruction results across different object categories. Each column corresponds to one stimulus category, and each row shows the stimulus image (Ground Truth), the reconstruction generated by BrainFLORA\cite{li2025brainflora}, and the reconstruction produced by our method.}
    \label{fig:reconstruction}
\end{figure*}

\noindent\textbf{Overall unification.}
UniBraD therefore addresses multimodal and multitask neural decoding through a progressive decomposition of modality and task heterogeneity.
At the \textbf{representation level}, modality-specific stems preserve the native spatial or temporal structures of fMRI, EEG, and MEG while exposing a common neural abstraction.
At the \textbf{model level}, the shared cross-attention tokenizer transforms variable-format neural units into fixed-length brain tokens, while MoE--LoRA introduces lightweight modality specialization within a shared generative backbone.
At the \textbf{task level}, instruction conditioning allows retrieval, reconstruction, and caption generation to operate on the same neural representation.
This hierarchical design enables heterogeneous neural modalities and decoding objectives to share a common model without forcing either their raw measurements or their output spaces to be identical.

\section{Results}

We evaluate UniBraD on THINGS-fMRI, THINGS-EEG2, and THINGS-MEG to examine its unified decoding capability across heterogeneous neural modalities and tasks. The experiments are organized around four aspects: 1) we evaluate semantic retrieval to assess whether the shared brain-token representation supports discriminative alignment across fMRI, EEG, and MEG; 2) we examine image reconstruction and caption generation to evaluate visual and linguistic decoding within the same backbone; 3) we present brain-guided image editing results to investigate the extensibility of the unified task interface; 4) ablation studies and interpretability analyses examine the contributions of the main model components and the neural patterns captured by UniBraD.

\subsection{Multimodal Neural Retrieval}

We first evaluate the discriminative decoding capability of UniBraD on the THINGS-EEG2, THINGS-MEG, and THINGS-fMRI datasets. As reported in Tab.~\ref{tab:retrieval_full}, UniBraD achieves the best retrieval accuracy across the three modalities, candidate-set sizes, and reported Top-$k$ settings. The performance gap is small in the easiest 2-way setting and becomes substantially larger as the number of candidates increases, indicating that the unified brain-token representation is particularly effective for fine-grained semantic discrimination.

On THINGS-EEG2, UniBraD obtains Top-1 accuracies of 97.06\%, 92.50\%, 83.54\%, and 38.55\% in the 2-way, 4-way, 10-way, and 200-way settings, respectively. In the 200-way setting, the strongest previous Top-1 result is 25.35\%, whereas UniBraD reaches 38.55\%, an absolute improvement of 13.20 \%. Its 200-way Top-5 accuracy is 71.50\%, exceeding the previous best result of 57.30\% by 14.20 \%.

On THINGS-MEG, UniBraD reaches Top-1 accuracies of 88.74\%, 75.27\%, and 57.26\% in the 2-way, 4-way, and 10-way settings. For 200-way retrieval, it achieves 14.75\% Top-1 and 38.00\% Top-5 accuracy, compared with previous best values of 8.00\% and 24.38\%. These correspond to absolute gains of 6.75 and 13.62 \%, respectively.

The largest high-way gain is observed on THINGS-fMRI. UniBraD obtains Top-1 accuracies of 99.20\%, 97.67\%, and 93.94\% in the 2-way, 4-way, and 10-way settings. In the 100-way setting, Top-1 accuracy increases from the previous best value of 28.33\% to 75.33\%, while Top-5 accuracy increases from 63.33\% to 94.33\%. The corresponding absolute improvements are 47.00 and 31.00 \%. Overall, the results in Tab.~\ref{tab:retrieval_full} show that the shared architecture retains strong modality-specific decoding ability while providing the largest advantage in the more difficult high-way retrieval settings.

\begin{figure*}
    \centering
    \includegraphics[width=0.95\linewidth]{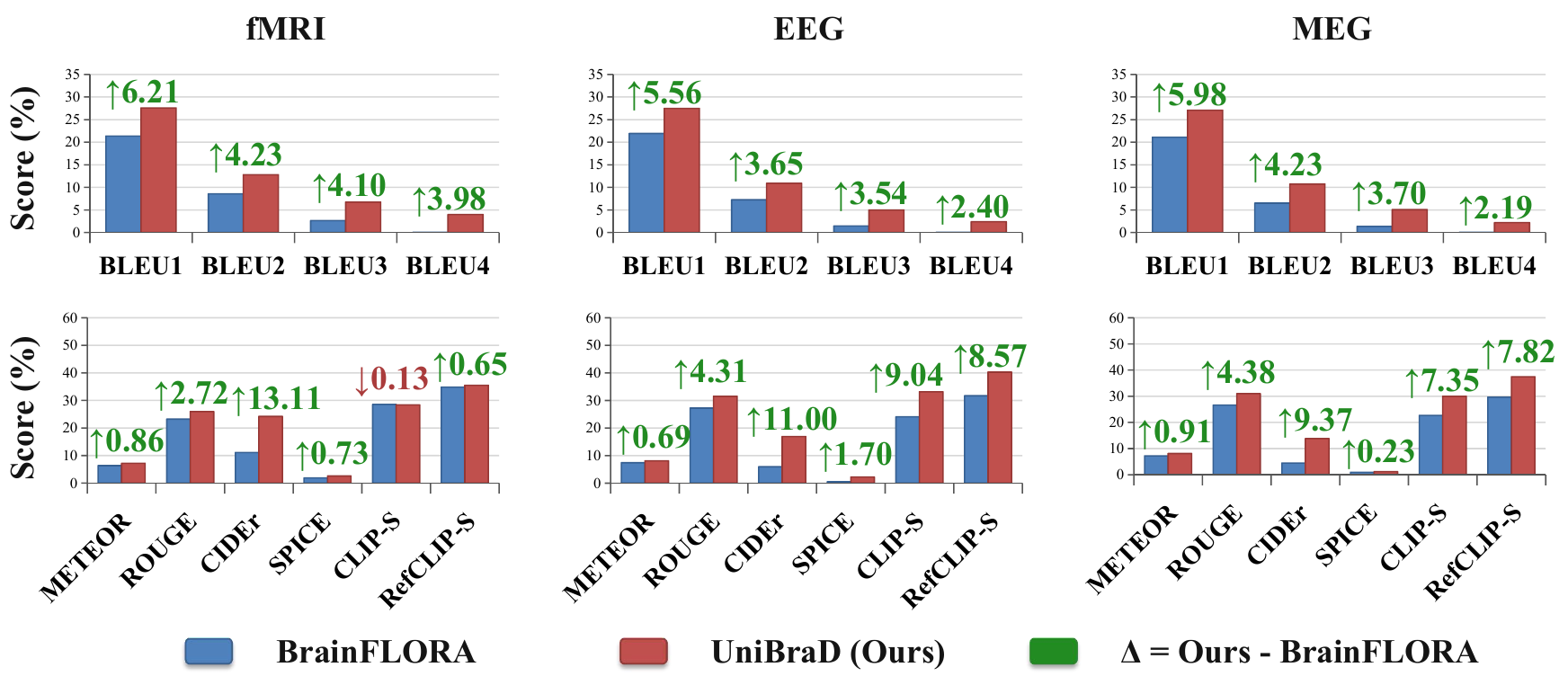}
    \caption{\textbf{Comparison of caption generation performance between BrainFLORA and UniBraD across fMRI, EEG, and MEG.}
The top row reports N-gram-based metrics (BLEU1--4), while the bottom row reports semantic and generative metrics, including METEOR, ROUGE, CIDEr, SPICE, CLIP-S, and RefCLIP-S. BrainFLORA scores are converted to the same percentage scale as UniBraD for direct comparison. Green and red annotations indicate the absolute performance difference $\Delta=\mathrm{UniBraD}-\mathrm{BrainFLORA}$, where upward green arrows denote improvements and the downward red arrow denotes a decrease.}
    \label{fig:captioncomparison}
\end{figure*}

\subsection{Image Reconstruction Across Neural Modalities}

We next evaluate visual reconstruction from fMRI, EEG, and MEG. Quantitative results are reported in Tab.~\ref{tab:multimodal_image_reconstruction_comparison}, and qualitative comparisons are presented in Fig.~\ref{fig:reconstruction}. Since the evaluation metrics characterize different aspects of reconstruction quality, we separately analyze low-level structural fidelity and high-level perceptual or semantic correspondence.

For fMRI, UniBraD shows clear improvements in high-level semantic correspondence. Specifically, AlexNet(5) similarity increases from 0.6220 to 0.6672 and CLIP similarity from 0.5760 to 0.6549, while the SwAV distance decreases from 0.6610 to 0.6513. AlexNet(2) remains nearly unchanged (0.5950 vs. 0.5951), and Inception similarity is comparable to BrainFLORA (0.6040 vs. 0.6034). In contrast, SSIM decreases from 0.3480 to 0.3216. These results indicate that UniBraD primarily improves high-level perceptual and semantic consistency for fMRI reconstruction rather than uniformly optimizing low-level structural similarity.

For EEG, UniBraD achieves the best SSIM, Inception, and SwAV scores among the compared methods, reaching 0.3662, 0.7378, and 0.5793, respectively. Compared with BrainFLORA, AlexNet(5), Inception, and CLIP increase from 0.7080, 0.6070, and 0.6350 to 0.8045, 0.7378, and 0.7661, while the SwAV distance decreases from 0.6250 to 0.5793. Although ATM-S remains stronger on AlexNet(2), AlexNet(5), and CLIP, UniBraD provides a more balanced improvement across structural and high-level perceptual metrics. The advantage is particularly pronounced for MEG, where UniBraD achieves the best performance across all reported metrics. Compared with BrainFLORA, SSIM increases from 0.2610 to 0.3542, AlexNet(2) from 0.5450 to 0.6354, AlexNet(5) from 0.5950 to 0.7096, Inception from 0.5530 to 0.6778, and CLIP from 0.5860 to 0.7149, while the SwAV distance decreases from 0.6880 to 0.6133. These results demonstrate that the unified representation is particularly effective in improving reconstruction quality for electrophysiological signals.

The qualitative results in Fig.~\ref{fig:reconstruction} are consistent with these quantitative observations. Compared with BrainFLORA, UniBraD preserves more fine-grained details of the stimulus image (Ground Truth) while maintaining the correct core object category. For example, the reconstructed outputs retain a flower for orchid, a chain-like structure for chain, an aquatic animal for eel, a bowl-shaped dessert for creme brulee, a bird for seagull, and a wooden stand for easel. Nevertheless, fine-grained appearance, viewpoint, and object attributes can still deviate from the ground-truth stimulus, as illustrated by the cruise-ship example. These observations are consistent with the improvements in high-level perceptual and semantic metrics, while also indicating that precise recovery of low-level visual details remains challenging.

\begin{table*}[t]
\vspace{-2mm}
    \centering
    \caption{Qualitative comparison of generated captions. Green text indicates content consistent with the ground truth, while red text highlights incorrect or inconsistent descriptions.}
    \includegraphics[width=\linewidth]{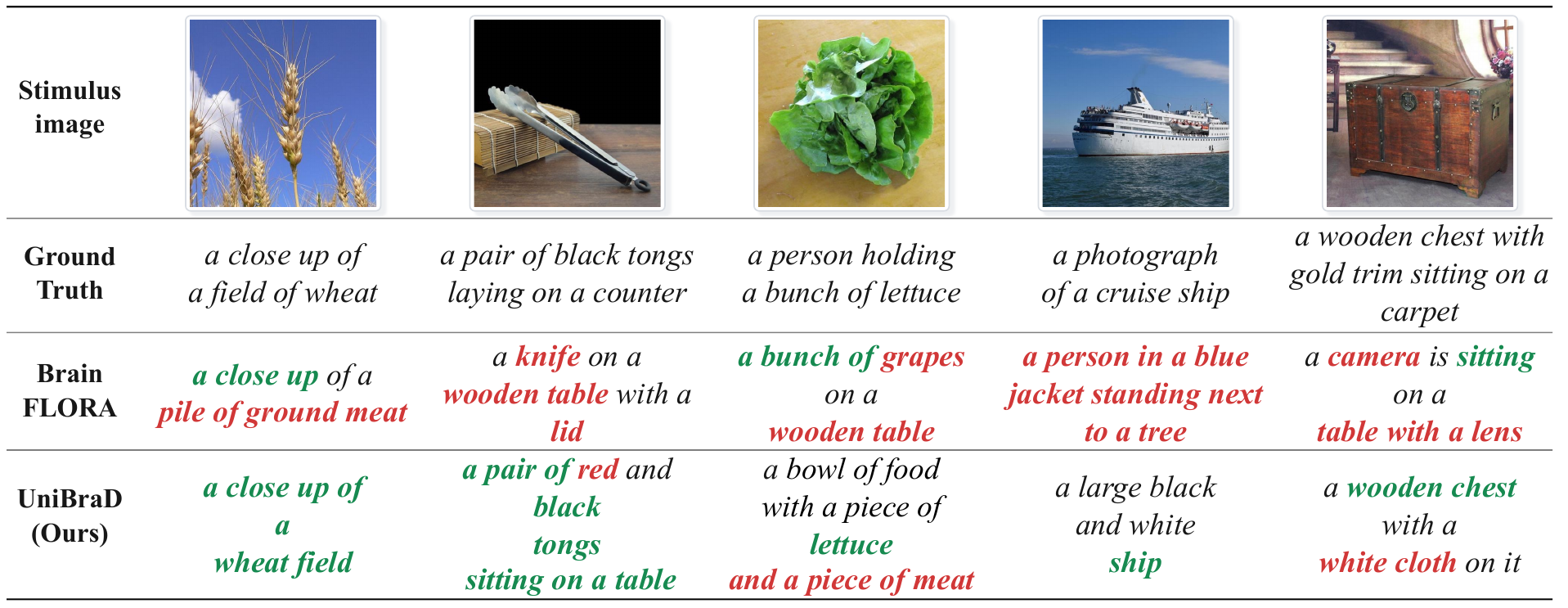}
    \label{tab:caption_visualization}
    \vspace{-5mm}
\end{table*}

\subsection{Caption Generation Across Neural Modalities}

Caption-generation performance is summarized in Fig.~\ref{fig:captioncomparison}. UniBraD achieves consistent improvements on nearly all metrics, outperforming BrainFLORA in 29 out of 30 modality--metric comparisons. For the N-gram-based metrics, UniBraD improves BLEU1--4 by 6.21, 4.23, 4.10, and 3.98 \% on fMRI; 5.56, 3.65, 3.54, and 2.40 points on EEG; and 5.98, 4.23, 3.70, and 2.19 points on MEG, respectively. Similar gains are observed on semantic and generative metrics. In particular, CIDEr increases by 13.11, 11.00, and 9.37 points for fMRI, EEG, and MEG, respectively, indicating improved agreement with the reference descriptions. UniBraD also yields substantial gains in CLIP-S and RefCLIP-S for EEG ($+9.04$ and $+8.57$ points) and MEG ($+7.35$ and $+7.82$ points), suggesting stronger semantic consistency between generated captions and visual content. The only exception is CLIP-S on fMRI, which shows a marginal decrease of 0.13 points, while all other fMRI metrics improve. Overall, these results demonstrate that the unified brain-token representation supports robust language generation across heterogeneous neural modalities rather than benefiting a single signal type.

Tab.~\ref{tab:caption_visualization} provides representative qualitative examples. The generated captions retain the central category terms for wheat, tongs, lettuce, cruise ship, and chest. The wheat caption is a close paraphrase of the reference, and the tongs caption preserves both the object and tabletop context while changing the stated colors. The lettuce example retains the target object but introduces an unsupported food context, the cruise-ship example is shortened to a more generic ship description, and the chest example preserves the object while changing the surrounding attribute from gold trim to a white cloth. These examples show that category-level semantics are generally retained, whereas attributes, relations, and contextual details remain less stable.

\begin{figure}
    \centering
    \includegraphics[width=\linewidth]{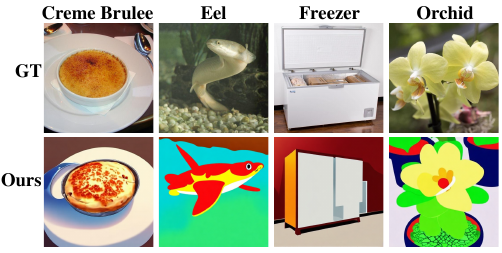}
    \caption{Qualitative results of animated-style image editing. The top row contains the stimulus images (GT), and the bottom row contains the corresponding edited outputs generated by UniBraD (Ours).}
    \label{fig:editing}
\end{figure}

\subsection{Brain-Guided Image Editing}

Building upon the joint optimization described above, we further observe that UniBraD exhibits the ability to perform instruction-guided brain-to-image editing.
As illustrated in Fig.~\ref{fig:editing}, the model can transform neurally reconstructed images into an animated
style following textual instructions, while largely preserving
their visual semantics.
These qualitative examples suggest the potential of our
unified framework to extend brain decoding beyond visual
reconstruction toward brain-guided visual manipulation.

\begin{table*}[t]
\centering
\caption{
Ablation study on LoRA modules in different projection layers and branches on fMRI.
A $\xmark$ indicates that the corresponding LoRA module is removed.
The best result for each metric is highlighted in \textbf{bold}.
}
\label{tab:lora_ablation}

\setlength{\tabcolsep}{4.5pt}
\renewcommand{\arraystretch}{1.10}

\resizebox{\textwidth}{!}{%
\begin{tabular}{lcc|cccccccc}
\toprule

\multirow{2}{*}{\textbf{Projection}} &
\multicolumn{2}{c|}{\textbf{LoRA Branch}} &
\multirow{2}{*}{\textbf{PixCorr} $\uparrow$} &
\multirow{2}{*}{\textbf{SSIM} $\uparrow$} &
\multirow{2}{*}{\textbf{Alex(2)} $\uparrow$} &
\multirow{2}{*}{\textbf{Alex(5)} $\uparrow$} &
\multirow{2}{*}{\textbf{Inception} $\uparrow$} &
\multirow{2}{*}{\textbf{EffNet} $\downarrow$} &
\multirow{2}{*}{\textbf{SwAV} $\downarrow$} &
\multirow{2}{*}{\textbf{CLIP} $\uparrow$} \\

& \textbf{Understanding} & \textbf{Generation}
& & & & & & & & \\
\midrule

Full & &
& 0.0790
& 0.3216
& 0.5951
& 0.6672
& 0.6034
& \textbf{0.8120}
& 0.6513
& 0.6549 \\

$q$
& $\xmark$
& $\xmark$
& 0.0439
& 0.2898
& 0.5921
& 0.6424
& \textbf{0.6424}
& 0.9455
& 0.6336
& \textbf{0.6563} \\

$q$
& 
& $\xmark$
& 0.0261
& 0.3149
& 0.5861
& 0.6548
& 0.5914
& 0.9388
& 0.6354
& 0.6557 \\

$k$
&
& $\xmark$
& \textbf{0.0879}
& \textbf{0.3587}
& 0.5709
& 0.5751
& 0.5796
& 0.9650
& 0.6560
& 0.5652 \\

$v$
& $\xmark$
& $\xmark$
& 0.0535
& 0.3571
& \textbf{0.6275}
& \textbf{0.7017}
& 0.6312
& 0.9501
& \textbf{0.6250}
& 0.6242 \\

$v$
&
& $\xmark$
& 0.0291
& 0.3257
& 0.5952
& 0.6359
& 0.6224
& 0.9602
& 0.6397
& 0.6394 \\

$o$
&
& $\xmark$
& 0.0239
& 0.3286
& 0.5836
& 0.6430
& 0.6396
& 0.9581
& 0.6375
& 0.6274 \\

\bottomrule
\end{tabular}%
}
\end{table*}

\begin{table}[t]
\centering
\caption{Ablation study of the encoder loss components on brain-to-image (B2I) and image-to-brain (I2B) retrieval.
The best result for each metric is highlighted in \textbf{bold}.}
\label{tab:ablation}

\setlength{\tabcolsep}{2pt}
\renewcommand{\arraystretch}{1}

\begin{tabular*}{\columnwidth}{
    @{\extracolsep{\fill}}
    ccc|
    cccc
    @{}
}
\toprule
\multicolumn{3}{c}{\textbf{Encoder Loss}} &
\multicolumn{2}{c}{\textbf{B2I Retrieval}} &
\multicolumn{2}{c}{\textbf{I2B Retrieval}} \\
\cmidrule(lr){1-3}
\cmidrule(lr){4-5}
\cmidrule(lr){6-7}

$\mathcal{L}_{\mathrm{cls}}$ &
$\mathcal{L}_{\mathrm{prior}}$ &
$\mathcal{L}_{1}$ &
\textbf{Top-1} &
\textbf{Top-5} &
\textbf{Top-1} &
\textbf{Top-5} \\
\midrule

\checkmark & \checkmark & \checkmark
& 0.7533
& 0.9433
& 0.8000
& 0.9567 \\

\checkmark & \checkmark & 
& \textbf{0.7700}
& 0.9333
& 0.8300
& \textbf{0.9600} \\

\checkmark &  & \checkmark
& 0.7600
& \textbf{0.9467}
& \textbf{0.8467}
& \textbf{0.9600} \\

\bottomrule
\end{tabular*}
\vspace{-2mm}
\end{table}

\subsection{Ablation Studies and Analytical Experiments}

\textbf{Ablation studies. } Tab.~\ref{tab:ablation} reveals a trade-off between discriminative retrieval and reconstruction-oriented representation learning. Removing either $L_{1}$ or $L_{\mathrm{prior}}$ slightly improves several retrieval metrics, suggesting that optimizing only a subset of the objectives allows the encoder to place greater emphasis on discriminative semantic alignment. In contrast, the full objective jointly combines $L_{\mathrm{cls}}$ with the reconstruction-related $L_{\mathrm{prior}}$ and $L_{1}$, which additionally require the neural representation to preserve visual structure and generative information. These objectives are not fully aligned with retrieval, where the representation primarily needs to maximize semantic separability, and their joint optimization can therefore introduce competing gradients between discriminative and generative objectives. Consequently, the full setting sacrifices a modest amount of peak retrieval performance, e.g., B2I @1 decreases from 0.7700 to 0.7533 and I2B @1 from 0.8467 to 0.8000 compared with the best task-biased variants. Nevertheless, this trade-off is intentional: UniBraD is designed as a unified multitask decoder rather than a retrieval-specific model, and retaining both $L_{\mathrm{prior}}$ and $L_{1}$ provides the visual information required for subsequent reconstruction while maintaining competitive retrieval accuracy. The full objective therefore represents a balanced optimization between semantic discrimination and generative fidelity.

We further examine the effects of LoRA adapters attached to different attention projections in the understanding and generation branches. As shown in Tab.~\ref{tab:lora_ablation}, different projections exhibit distinct trade-offs between low-level perceptual fidelity and high-level semantic consistency. Removing the $q$-projection LoRA from both branches decreases PixCorr and SSIM from 0.0790 and 0.3480 to 0.0439 and 0.2898, respectively. A similar tendency is observed when only the generation-side $q$-LoRA is removed: PixCorr further decreases to 0.0261, whereas CLIP remains substantially higher than the full setting at 0.6557. These results indicate that the $q$-projection adaptation contributes to preserving low-level reconstruction fidelity, while its removal shifts the model toward stronger high-level semantic correspondence.

A complementary behavior is observed for the $k$-projection. Removing the generation-side $k$-LoRA yields the highest PixCorr and SSIM scores of 0.0879 and 0.3587, but substantially degrades Alex(5), Inception, EffNet, SwAV, and CLIP, with CLIP decreasing from 0.5760 to 0.5652. This indicates that the $k$-projection adapter is more closely associated with maintaining high-level feature and semantic correspondence than with optimizing pixel-level similarity. For the $v$-projection, removing only the generation-side adapter considerably decreases PixCorr, whereas removing the adapters from both branches improves Alex(2), Alex(5), and SwAV. Such non-monotonic behavior suggests that the understanding and generation adapters interact through the shared representation rather than contributing independently. Finally, removing the generation-side $o$-LoRA substantially reduces PixCorr while leaving CLIP nearly unchanged, indicating its stronger influence on visual feature integration than on semantic alignment.

Overall, the ablations reveal that the LoRA modules at different projections play complementary roles rather than uniformly improving every reconstruction metric. The complete configuration therefore serves as a balanced operating point between perceptual fidelity and semantic consistency, which is particularly important for UniBraD under joint understanding and generation objectives.

\textbf{Computational efficiency.}
Tab.~\ref{tab:complexity} compares the computational efficiency of UniBraD and BrainFLORA. We report the number of end-to-end trainable parameters for each modality-specific setting. UniBraD requires only 68.845M trainable parameters for fMRI and 65.303M for EEG and MEG, compared with 167.820M for BrainFLORA. This corresponds to parameter reductions of 59.0\% for fMRI and 61.1\% for EEG and MEG, demonstrating that UniBraD achieves a substantially more parameter-efficient adaptation to different neural modalities.
We additionally measure the end-to-end FLOPs per sample using the captions generated on the same 500-sample evaluation set. The calculation includes the neural encoder or adapter, the feature bridging modules, and autoregressive language-model decoding. Under the actual output-length protocol, UniBraD requires 4.617 TFLOPs per sample, slightly lower than the 4.653 TFLOPs required by BrainFLORA, corresponding to a 0.8\% reduction. The average generation lengths are 10.23 decoding steps for UniBraD and 14.73 for BrainFLORA. Therefore, this result represents the observed end-to-end inference cost rather than a length-normalized decoder comparison. Overall, UniBraD maintains comparable inference cost while reducing the number of trainable parameters by approximately 59--61\%.

\begin{table}[t]
\centering
\caption{
Computational efficiency comparison with BrainFLORA.
The best result in each row is highlighted in bold.
$\downarrow$ indicates that lower values are better. ``-'' indicates that the inference FLOPs are identical
across all three input modalities.
}
\label{tab:complexity}

\setlength{\tabcolsep}{8pt}
\renewcommand{\arraystretch}{1.05}

\begin{tabular}{lccc}
\toprule
\textbf{Metric} &
\textbf{Modality} &
\textbf{BrainFLORA} &
\textbf{UniBraD} \\
\midrule

\multirow{3}{*}{Training Params (M) $\downarrow$}
& fMRI & 167.820 & \textbf{68.845} \\
& EEG  & 167.820 & \textbf{65.303} \\
& MEG  & 167.820 & \textbf{65.303} \\

\midrule

Inference FLOPs (T) $\downarrow$
& -
& 4.653 & \textbf{4.617} \\

\bottomrule
\end{tabular}
\end{table}

\begin{figure}
    \centering
    \includegraphics[width=\linewidth]{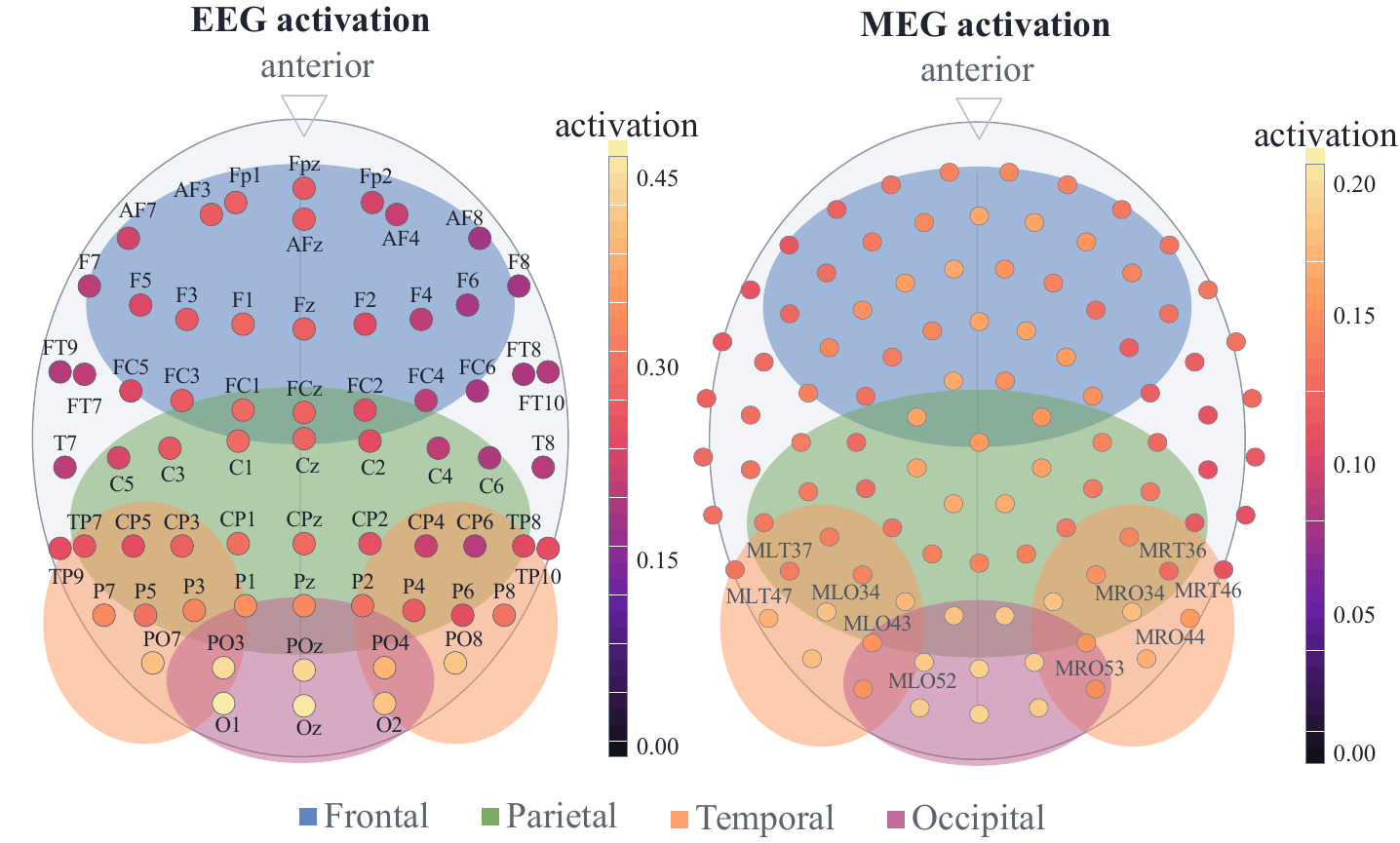}
    \caption{\textbf{Spatial topographies of EEG and MEG activation.}
EEG electrodes and MEG sensors are projected onto a common scalp layout and overlaid with major cortical regions, including the frontal, parietal, temporal, and occipital areas. Marker colors indicate activation magnitude according to the corresponding color scales, while the shaded anatomical regions facilitate comparison of spatial activation patterns across the two electrophysiological modalities.}
    \label{fig:activation}
\end{figure}

\textbf{Sensor-level spatial analysis.}
We further examine the spatial patterns learned from electrophysiological signals by mapping model-derived activation scores back to the native EEG and MEG sensor layouts, as shown in Fig.~\ref{fig:activation}. In both modalities, stronger responses are concentrated over posterior and posterolateral sensors, whereas frontal and central regions generally exhibit weaker and more homogeneous activations. For EEG, prominent responses appear around occipital and parieto-occipital electrodes, including Oz, O1/O2, PO3/PO4, and PO7/PO8. MEG exhibits a similar posterior-dominant distribution despite its different sensor organization and measurement mechanism.
These spatially non-uniform patterns are consistent with the visual nature of the decoding task and indicate that UniBraD relies on structured neural information rather than distributing attention uniformly across sensors. The qualitative consistency between EEG and MEG further suggests that the shared brain-token interface captures common visual information while preserving modality-dependent spatial organization. Nevertheless, these activation maps characterize model sensitivity rather than neural causality and should not be interpreted as precise functional localization.

\section{Conclusion}

In this study, we propose a unified multimodal and multitask framework for non-invasive brain decoding across fMRI, EEG, and MEG. By aligning modality-specific representations in a shared latent space and optimizing joint objectives, our approach achieves robust improvements in both retrieval and generative tasks. This demonstrates that a unified paradigm can effectively bridge inherent signal disparities while preserving task-critical information.
The mixture-of-experts (MoE) mechanism provides flexible adaptation to modality-dependent variance. By routing low-rank experts within a shared backbone, the model retains the benefits of parameter sharing while dynamically accommodating discrepancies in signal quality and structure.
Despite these advances, limitations remain. First, decoding fine-grained details from EEG and MEG is challenging due to the inherently bounded spatial precision of non-invasive recordings. Second, while mitigated, modality-dependent performance gaps persist, indicating that representational alignment alone cannot fully compensate for fundamental differences in signal fidelity. Third, the reliance on paired neural and visual data restricts scalability in weakly supervised environments.
Future work will address these constraints by incorporating auxiliary modalities and self-supervised paradigms to enhance robustness under limited supervision. Additionally, explicitly modeling temporal dynamics could further improve electrophysiological decoding. Ultimately, extending this framework to higher-order cognitive tasks—such as reasoning or long-form generation—may yield deeper insights into the interplay between neural representations and complex cognition.

\bibliographystyle{IEEEtran}
\bibliography{references}

\end{document}